\documentclass[letterpaper]{article} %
\usepackage[preprint]{aaai2027}  %
\copyrighttext{Accepted at the AAAI Conference on Artificial Intelligence (\mbox{AAAI-27}). This version includes the Technical Supplement.}  %
\usepackage[hyphens]{url}  %
\usepackage{graphicx} %
\usepackage{natbib}  %
\usepackage{caption} %
\DeclareCaptionStyle{ruled}{labelfont=normalfont,labelsep=colon,strut=off} %
\usepackage{algorithm}
\usepackage{algpseudocode}  %

\usepackage{booktabs}
\usepackage{amsmath}   %
\usepackage{amssymb}   %
\usepackage{placeins}  %
\usepackage{multirow}  %
\usepackage{colortbl}  %
\usepackage{xspace}    %

\newcommand{\methodname}{FlowQmap\xspace}
\newcommand{\parhead}[1]{\noindent\textbf{#1}}

\title{\methodname: Flow Matching with Training-Free Physics Consistency for Fast Multi-Parametric Quantitative MRI}

\author{
    Shiran Yu,
    Alin Achim,
    Mohammad Golbabaee
}
\affiliations{
    University of Bristol, Bristol, United Kingdom\\
    \{shiran.yu, alin.achim, m.golbabaee\}@bristol.ac.uk
}

\definecolor{deltaup}{HTML}{C0392B}   %
\definecolor{deltadown}{HTML}{1E8449} %

\begin{document}

\maketitle

\begin{abstract}
Magnetic Resonance Fingerprinting (MRF) enables fast multi-parametric tissue mapping from a single, highly undersampled acquisition. However, its aggressive undersampling introduces severe aliasing artefacts into the reconstructed images. While learned image priors suppress this aliasing more effectively than classical methods, task-specific learning frameworks 
entangle the forward operator with the image prior within their network weights, requiring costly retraining for different acquisition settings. To address this, we present \methodname{}, a generative framework based on a flow-matching network trained to model patch-wise 3D MRF image priors decoupled from the downstream reconstruction task. Reconstruction is formulated via an operator-splitting scheme that allows training-free adaptation to different acceleration factors within one trajectory design. During inference, this task-agnostic prior is integrated with nonlinear Bloch constraints and subject-specific $k$-space data consistency. Evaluated on in-vivo 3D MRF healthy brain scans with different acceleration factors, \methodname{} outperforms established MRF baselines in quantitative mapping accuracy. Furthermore, it demonstrates significant improvements over generic flow-based solvers in both reconstruction fidelity and runtime efficiency, underscoring the benefit of tailoring generative models to specialised MRF physics. 
\end{abstract}

\begin{links}
    \link{Code}{https://github.com/shiran-yu/FlowQmap}
\end{links}

\section{Introduction}
Magnetic Resonance Fingerprinting (MRF)~\cite{Ma2013MagneticRF} is a time-efficient quantitative MRI (qMRI) technique for single-scan, multi-parametric tissue mapping (e.g., T1, T2 relaxation times) with high comparability across scanners and sites.
It applies transient-state excitation pulses to generate tissue-specific temporal signal profiles (“fingerprints”) while employing $k$-space undersampling to accelerate acquisition. Reconstruction typically proceeds by recovering a time-series of magnetisation images (TSMI) from these undersampled measurements and matching each voxel's fingerprint against a Bloch dictionary to quantify tissue properties. However, aggressive undersampling introduces severe aliasing artefacts into the images,  necessitating advanced reconstruction methods to mitigate them.

Variational MRF reconstruction approaches impose 
sparsity and low-rank regularisations solved via operator splitting methods~\cite{mazor2018low,%
Cao2021OptimizedMS,Golbabaee2020CompressiveMQ}. While training-free, these priors lack sufficient expressive power, 
resulting in suboptimal reconstructions at highly accelerated acquisitions. More recent deep learning MRF methods address this by leveraging data-driven priors combined with the strong representational capacity of neural networks%
~\cite{Fang2019DeepLF,chen2020compressive,li2024deep,Mayo2024DenoisingDP}. However, most existing deep learning baselines rely on task-specific, end-to-end training that entangles the 
acquisition model directly into the network weights. Consequently, any shift in scanning protocols, such as modified sampling trajectories or different acceleration factors, demands resource-intensive model retraining on fully matched training datasets that need to be acquired, hence significantly limiting their practical utility.

Recently, Flow Matching (FM) generative models have emerged as an effective framework for image generation and inverse problems~\cite{Lipman2022FlowMF,Kim2025FlowDPSFP}. Here, image priors are learned via an unconditional FM model trained exclusively on  
reference images, decoupled from downstream reconstruction tasks. The acquisition model enters only during inference, using measurement-consistency guidance to steer the generation process, enabling training-free 
adaptation to altered acquisition settings by updating the consistency terms at reconstruction time.
However, existing FM solvers are primarily optimised for linear inverse problems, such as natural image restoration~\cite{Martin2024PnPFlowPI} or qualitative Cartesian MRI~\cite{Luo2025UnsupervisedAM}. Consequently, their data-consistency updates are often too coarse for the highly ill-conditioned MRF acquisition operators, which slows convergence and degrades reconstruction quality, and they do not enforce the nonlinear Bloch constraints of qMRI within the reconstruction loop.

We introduce \methodname{}, to our knowledge the first flow-matching reconstruction framework for multi-parametric qMRI/MRF. Our key contributions are as follows:

\begin{itemize}
\item \textbf{3D MRF flow-matching prior.} 
A 3D patch-wise unconditional
FM model trained on densely sampled MRF reference TSMIs, providing a standalone denoising prior for 
reconstruction at different accelerations within one trajectory design.

\item \textbf{In-loop physics consistency.}
Formulated via operator splitting, reconstruction
integrates the FM prior with nonlinear Bloch constraints and subject-specific $k$-space data consistency, enabling training-free adaptation across accelerations.

\item \textbf{In-vivo validation.} 
Evaluated on whole-brain healthy subject MRF scans accelerated at $4\times$ and $8\times$, \methodname{} is shown capable of
outperforming established MRF baselines and off-the-shelf FM reconstruction methods in mapping accuracy.
\end{itemize}

\section{Related Work}
\parhead{Classical MRF reconstruction.} Early MRF methods reconstructed the image time-series by a single adjoint backprojection
and matching each voxel's fingerprint to the Bloch
dictionary~\cite{jiang2015mr,McGivney2014SVDCF}. 
To better handle undersampling, optimisation-based approaches adopted operator splitting to
 iteratively enforce $k$-space consistency alongside the
Bloch constraint~\cite{Davies2013ACS,asslander2018low,golbabaee2020coverblip}. Later works also added
low-rank and sparsity image priors to reduce aliasing, from global
low-rank~\cite{mazor2018low,zhao2018improved} to locally low-rank
(LLR)~\cite{Cao2021OptimizedMS}, sparsity~\cite{lima2019sparsity}, and low-rank plus total
variation~\cite{Golbabaee2020CompressiveMQ}. Though helpful, these priors
have limited modelling capacities, often over-smoothing fine anatomies or leaving residual aliasing at high acceleration.

\parhead{Learned MRF reconstruction.} 
Supervised post-processing networks are tied to acquisition settings to restore reconstructions from specific undersampling artefacts~\cite{Fang2019DeepLF,soyak2021channel,Cheng2022HighResolution3M,li2024deep}.
Unrolled networks include the MRF physics into the architecture for greater
robustness, but they also tie each trained model to one acquisition~\cite{chen2020compressive,li2023learned}.
Recent 3D MRF extensions still train a separate model for each acceleration on paired data~\cite{zou2025sotip,urman2026spurig}. Self-supervised methods remove dependencies on reference maps and can adapt per scan, but demand expensive \emph{de novo} network retraining per subject over thousands of iterations, which is highly slow and mostly confined to 2D~\cite{hamilton2022self,mayo2024deep,11515620}. 
None of these reuse a single model as a standalone prior across varying acquisition settings.

\parhead{Generative priors for inverse problems.}
A separate line of work reconstructs with an unconditional generative prior, a flow-matching or diffusion model trained on clean images, decoupled from the downstream reconstruction task~\cite{Lipman2022FlowMF,Liu2022FlowSA}. The acquisition model enters only at inference, through training-free measurement-consistency steps that guide the generative process~\cite{Martin2024PnPFlowPI,Zhang2024ImprovingDI,CHUNG2022102479,song2022solving,song2021scorebased,NEURIPS2021_7d6044e9,Kim2025FlowDPSFP}.
Developed for generic inverse problems, these solvers have reached compressed-sensing MRI through flow matching and 3D volumes through patch-based training~\cite{Luo2025UnsupervisedAM,Hu2024LearningIP,Sanda2025PatchBasedDF}. 
In qMRI beyond fingerprinting they recover only one or a few maps from longer multi-contrast acquisitions~\cite{wang2024qmri,wang2026q3}.
Within MRF, an early diffusion prior enforces no data consistency~\cite{Mayo2024DenoisingDP}, and MRF-DiPh~\cite{Mayo2025PhysicsIG} adds a physics step but relies on a prior conditioned on the acquisition setting, which requires retraining per acquisition scheme. Both approaches are limited to 2D imaging.

\section{Preliminaries}

\begin{figure*}[!t]
\centering
\includegraphics[width=\textwidth]{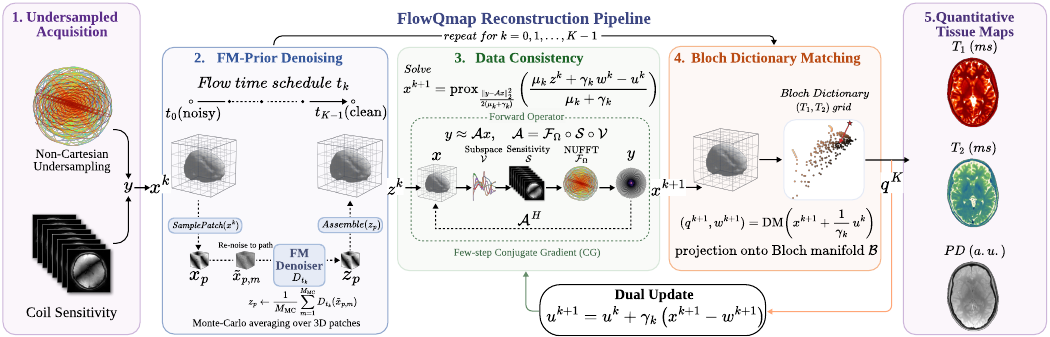}
\caption{The \methodname pipeline. A single unconditionally trained FM prior
reconstructs both accelerations with no retraining. From the undersampled measurement~(1),
each of $K$ iterations applies FM-prior denoising~(2), data consistency through
$\mathcal{A}$~(3), and in-loop dictionary matching projecting
onto the Bloch manifold $\mathcal{B}$ with a dual update~(4), yielding the T1/T2/PD
maps~(5).}
\label{fig:pipeline}
\end{figure*}

\subsection{The MRF Inverse Problem}
MRF acquisition follows a spatiotemporal compressed sensing model, with reconstruction formulated as a nonlinear
inverse problem under the Bloch constraint:
\begin{equation}
y \approx \mathcal{A}x\quad\text{such that}\quad x_v = B(q_v)\ \ \forall v: \text{voxels},
\label{eq:inverse}
\end{equation}
where $y$ is the acquired measurement, and we seek to estimate quantitative tissue maps $q=(\mathrm{T1},\mathrm{T2},\mathrm{PD})$\textemdash including   longitudinal and transverse
relaxation times and proton density\textemdash over $N$ voxels. The nonlinear Bloch response model $B$ voxel-wise encodes these $q$-maps
into $s$-dimensional fingerprints within the TSMI $x\in\mathbb{C}^{s\times N}$:
\begin{equation}
x_v = B(q_v) = \mathrm{PD}_v\,\phi(\mathrm{T1}_v,\mathrm{T2}_v),
\label{eq:bloch}
\end{equation}
where $\phi(\mathrm{T1},\mathrm{T2})$ denotes the fingerprint signal generated from the relaxation times, scaled by a complex-valued PD. The linear forward operator $\mathcal{A}$ maps the TSMI to multicoil $k$-space measurements $y\in \mathbb{C}^{L\times \text{coil} \times n_k}$ across $L$ time frames, sampled at $n_k$ spatial-frequency locations per coil and per frame and undersampled at each frame by an acceleration factor $R$.
The operator models coil sensitivity profiles $\mathcal{S}$, a non-uniform Fourier transform $\mathcal{F}_\Omega$ that evaluates each time frame on its sampling trajectory $\Omega$, and a linear subspace embedding $\mathcal{V}$~\cite{McGivney2014SVDCF} which compresses the $L$ acquired time frames into a sufficiently smaller dimension $s\ll L$ for the TSMI fingerprints, thereby reducing the memory and computational cost of reconstruction.

The reconstruction uses an MRF dictionary $\mathcal{D} =\{\phi(j)\}_{j\in \text{LUT}}$, structured as a lookup table (LUT) of finely sampled, discretised $(\mathrm{T1},\mathrm{T2})$ pairs with their precomputed Bloch fingerprints~\cite{McGivney2014SVDCF}. Projecting an estimate $x$ onto the Bloch constraints in~\eqref{eq:inverse}
is approximated by dictionary matching (DM) using a  voxel-wise search over $\mathcal{D}$:
\begin{equation}
q_v \leftarrow \mathrm{DM}(x_v)\approx\arg\min_{q}\|x_v-B(q)\|_2,
\label{eq:dictmatch}
\end{equation}
with $\mathrm{DM}(x_v)=\arg\min_{\mathrm{PD},\,j\in\mathrm{LUT}}\|x_v-\mathrm{PD}\,\phi(j)\|_2$.

\subsection{Flow Matching}
Flow matching learns a velocity field whose flow transports a noise distribution to the distribution of data, e.g., the manifold of clean reference images \cite{Lipman2022FlowMF}. The same velocity field also gives a one-step denoiser that returns the expected clean data sample from a noisy input, and we use this denoiser as our image prior.

The flow is built on a straight-line interpolation between a pure Gaussian noise sample $x_0\sim\mathcal{N}(0,I)$ and a clean data (image) sample $x_1\sim p_{\mathrm{data}}$,
\begin{equation}
x_t=(1-t)\,x_0+t\,x_1,\qquad t\in[0,1],
\label{eq:flowpath}
\end{equation}
which moves the interpolating noisy sample $x_t$ from $x_0$ to $x_1$ at the constant velocity $x_1-x_0$ over time $t$. This per-pair velocity depends on the endpoints. Many pairs pass through the same point $x_t$, and averaging their velocities gives the marginal field $v^\star(x,t)=\mathbb{E}[x_1-x_0\mid x_t{=}x]$, which drives the ordinary differential equation (ODE)
\begin{equation}
\frac{\mathrm{d}x_t}{\mathrm{d}t}=v^\star(x_t,t),\qquad t\in[0,1].
\label{eq:flowode}
\end{equation}
Subsequently, the averaged velocity moves the whole noise distribution along the interpolant, reproducing the distribution of $x_t$ at every $t$ \cite{Lipman2022FlowMF}. Integrating it from a noise sample at $t{=}0$ then delivers a data sample at $t{=}1$.

We cannot evaluate the marginal field, so we cannot regress a network onto it. FM instead fits $v_\theta$ by the conditional flow-matching (CFM) loss, which regresses onto the per-pair velocity $x_1-x_0$ and needs only noise-data samples,
\begin{equation}
\mathcal{L}_{\mathrm{CFM}}(\theta)=\mathbb{E}_{t\sim\mathcal{U}[0,1],\,x_0,x_1}\big\|v_\theta(x_t,t)-(x_1-x_0)\big\|^2.
\label{eq:cfmloss}
\end{equation}
A mean-square regression is minimised by the conditional mean of its target, so the minimiser of \eqref{eq:cfmloss} is the marginal field, $v_\theta=v^\star$ \cite{Lipman2022FlowMF}.

The denoiser follows from the same field. On the straight line the data endpoint is one step from any point, $x_1=x_t+(1-t)(x_1-x_0)$. Given only $x_t{=}x$, the increment $x_1-x_0$ is unknown, and its best estimate is the conditional mean $v^\star(x,t)$. Substituting $v_\theta$ gives the one-step denoiser
\begin{equation}
D_t(x)=x+(1-t)\,v_\theta(x,t),
\label{eq:denoiser}
\end{equation}
which at the optimum $v_\theta=v^\star$ returns the posterior mean $\mathbb{E}[x_1\mid x_t{=}x]$, i.e., the minimum mean-square error estimate of the clean image given a flow sample at time $t$ \cite{Martin2024PnPFlowPI}. Computing it takes a single evaluation of $v_\theta$, whereas sampling integrates the ODE over many steps. This denoiser is our FM prior.

\begin{algorithm}[!t]
\caption{\methodname.\\ $\mathrm{DM}$: dictionary matching (projection onto the Bloch manifold $\mathcal{B}$); $\operatorname{prox}_f$: $k$-space data consistency; $D_{t_k}$: FM denoiser; $z$: denoiser output; $w$: Bloch estimate; $u$: dual variable; $\varepsilon_{p,m}$: i.i.d.\ $\mathcal{N}(0,I)$ noise; $\lambda,c$: prior and Bloch-penalty weights.}
\label{alg:flowqmap}
\begin{algorithmic}[1]
\Require $y$, $\mathcal{A}$, velocity network $v_\theta$, $\mathrm{DM}$, $K$, $\{t_k\}$, $\lambda$, $c$, $P$, $M_{\mathrm{MC}}$
\State $x \gets \arg\min_x \tfrac12\|y-\mathcal{A}x\|^2$ \Comment{CG initialisation}
\State $(q,w)\gets\mathrm{DM}(x)$,\ \ $u\gets 0$ \Comment{project onto $\mathcal{B}$}
\For{$k = 0,\dots,K-1$}
  \State $\mu_k\gets\lambda t_k^2/(1{-}t_k)^2$,\ \ $\gamma_k\gets c\,\mu_k$
  \State $\{x_p\}\gets\mathrm{SamplePatch}(x)$
  \Statex \hfill $\triangleright$~randomly shifted patches
  \For{$m = 1,\dots,M_{\mathrm{MC}}$}
  \State $\tilde{x}_{p,m}\gets t_k\,x_p+(1{-}t_k)\,\varepsilon_{p,m}$ \Comment{re-noise}
\EndFor
  \State $z_p\gets\tfrac{1}{M_{\mathrm{MC}}}\textstyle\sum_{m=1}^{M_{\mathrm{MC}}} D_{t_k}(\tilde{x}_{p,m})$
  \Statex \hfill $\triangleright$~Monte-Carlo denoising
  \State $z\gets\mathrm{Assemble}(\{z_p\})$ \Comment{reassemble volume}
  \State $x\gets\operatorname{prox}_{f/(\mu_k{+}\gamma_k)}\!\big((\mu_k z+\gamma_k w-u)/(\mu_k{+}\gamma_k)\big)$
  \State $(q,w)\gets\mathrm{DM}(x+u/\gamma_k)$ \Comment{project onto $\mathcal{B}$}
  \State $u\gets u+\gamma_k(x-w)$ \Comment{dual update}
\EndFor
\State \Return tissue maps $q$, TSMI $x$
\end{algorithmic}
\end{algorithm}

\begin{table*}[!t]
\centering
\small
\setlength{\tabcolsep}{4.5pt}
\begin{tabular}{llc ccc c ccc}
\toprule
 & & & \multicolumn{3}{c}{$R{=}8$} & & \multicolumn{3}{c}{$R{=}4$} \\
\cmidrule(lr){4-6}\cmidrule(lr){8-10}
Type & Method & TF-$R$
  & T1 MAPE\,$\downarrow$ & T2 MAPE\,$\downarrow$ & TSMI CD\,$\downarrow$
  & & T1 MAPE\,$\downarrow$ & T2 MAPE\,$\downarrow$ & TSMI CD\,$\downarrow$ \\
 & & & (\%) & (\%) & ($\times10^{-3}$) & & (\%) & (\%) & ($\times10^{-3}$) \\
\midrule
\multirow{4}{*}{Classical}
  & SVD-MRF  & $-$ & $14.97_{\pm0.94}$ & $29.44_{\pm2.22}$ & $38.60_{\pm3.88}$ & & $9.59_{\pm0.62}$ & $15.76_{\pm1.17}$ & $15.61_{\pm1.75}$ \\
  & MRF-ADMM & $-$ & $7.73_{\pm0.57}$ & $11.44_{\pm0.98}$ & $2.01_{\pm0.31}$ & & $5.49_{\pm0.43}$ & $7.74_{\pm0.71}$ & $1.00_{\pm0.17}$ \\
  & LLR      & $-$ & $8.38_{\pm0.59}$ & $7.79_{\pm0.66}$ & $3.25_{\pm0.41}$ & & $6.01_{\pm0.43}$ & $6.05_{\pm0.47}$ & $2.55_{\pm0.29}$ \\
  & LRTV     & $-$ & $6.53_{\pm0.43}$ & $7.65_{\pm0.58}$ & $2.71_{\pm0.38}$ & & $4.88_{\pm0.35}$ & $6.13_{\pm0.47}$ & $1.95_{\pm0.24}$ \\
\midrule
\multirow{1}{*}{Supervised}
  & ARNet   & $\times$ & $5.61_{\pm0.44}$ & $\underline{7.21}_{\pm0.63}$ & $1.14_{\pm0.20}$ & & $4.36_{\pm0.32}$ & $\underline{5.81}_{\pm0.50}$ & $\underline{0.70}_{\pm0.11}$ \\
\midrule
\multirow{3}{*}{Learned-prior}
  & MRF-PnP  & \checkmark & $\underline{5.54}_{\pm0.37}$ & $7.89_{\pm0.63}$ & $1.36_{\pm0.20}$ & & $\underline{4.29}_{\pm0.29}$ & $5.95_{\pm0.44}$ & $1.07_{\pm0.15}$ \\
  & FlowDPS  & \checkmark & $9.11_{\pm1.51}$ & $10.28_{\pm1.23}$ & $2.47_{\pm0.77}$ & & $8.79_{\pm1.48}$ & $9.97_{\pm1.20}$ & $2.30_{\pm0.74}$ \\
  & PnP-Flow & \checkmark & $5.56_{\pm0.68}$ & $7.35_{\pm0.57}$ & $\underline{1.04}_{\pm0.22}$ & & $5.06_{\pm0.78}$ & $6.48_{\pm0.65}$ & $0.85_{\pm0.23}$ \\
\midrule
\rowcolor{gray!15}
\textbf{Ours} & \textbf{\methodname} & \checkmark & $\mathbf{5.02}_{\pm0.46}$ & $\mathbf{6.91}_{\pm0.48}$ & $\mathbf{0.85}_{\pm0.13}$ & & $\mathbf{4.02}_{\pm0.36}$ & $\mathbf{5.64}_{\pm0.43}$ & $\mathbf{0.57}_{\pm0.09}$ \\
\bottomrule
\end{tabular}
\caption{Performance comparison at acceleration factors $R{=}8$ and $R{=}4$, reported as mean$\pm$SD
over the $11$ test subjects. The TF-$R$ column marks training-free adaptation across acceleration
factors, with \checkmark for a method that reconstructs both $R$ from a single checkpoint,
$\times$ for per-$R$ retraining and $-$ for no learned model. Best in bold, second best underlined.}
\label{tab:main}
\end{table*}

\section{Methodology}
We formulate MRF reconstruction as a constrained optimisation:
\begin{equation}
\min_{x\in\mathcal{B}}\ \tfrac12\|y-\mathcal{A}x\|^2+\lambda g(x),
\label{eq:objective}
\end{equation}
where $f(x)=\tfrac12\|y-\mathcal{A}x\|^2$ enforces $k$-space data fidelity, $g$ is a regularising image prior with parameter $\lambda>0$, and
$\mathcal{B}=\{x:x_v=B(q_v)\; \forall v\}$ represents the nonlinear Bloch constraint. 
Rather than parameterising $g$ in closed form, we adopt a plug-and-play (PnP) perspective: we learn an unconditional FM  prior over low-artefact reference TSMI patch distributions, and replace the proximal map of $g$ with the corresponding FM-based learned denoiser.

To decouple data fidelity, prior, and Bloch constraint, we introduce auxiliary variables $z$ and $w$, relaxing~\eqref{eq:objective} into
\begin{equation}
\min_{x,z,w}\ f(x)+\lambda g(z) + \iota_\mathcal{B}(w)+ \tfrac\mu2\|x-z\|^2 \; \text{s.t.} \;\;  x=w,
\end{equation}
with the Bloch constraint indicator function defined as $\iota_{\mathcal{B}}(w) = 0$ if $w \in \mathcal{B}$ and $+\infty$ otherwise. Here, the prior informed variable $z$ is coupled to the $k$-space consistent TSMI $x$ through a quadratic penalty $\mu>0$. The hard Bloch constraint $x = w\in \mathcal{B}$ is enforced via a dual variable $u$ with the following Augmented Lagrangian and penalty parameter $\gamma>0$~\cite{Boyd2011DistributedOA}:
\begin{align}
\mathcal{L}(x,z,w,u) =& f(x)+\lambda g(z) + \iota_\mathcal{B}(w) + \tfrac\mu2\|x-z\|^2 \\ & + \tfrac\gamma2\|x-w\|^2 {}+ \mathrm{Re}\langle u,\,x-w\rangle \nonumber
\end{align}
Alternating minimisation over $\mathcal{L}$ decouples the updates into three proximal\footnote{The proximal operator of function $h(x)$ with shrinkage parameter $\tau$ is defined as $\operatorname{prox}_{\tau h}(x):=\arg\min_{x'} \tfrac1{2\tau}\|x'-x\|^2+ h(x')$.} steps per iteration $k$ as described below (see Figure~\ref{fig:pipeline} for the overall reconstruction pipeline and Algorithm~\ref{alg:flowqmap} for step-by-step details). We use an iteration-dependent schedule for parameter $\mu_k$
characterised by the flow steps, and set $\gamma_k :=c\mu_k$ using a constant $c>0$.

\begin{figure*}[!t]
\centering
\includegraphics[width=\textwidth]{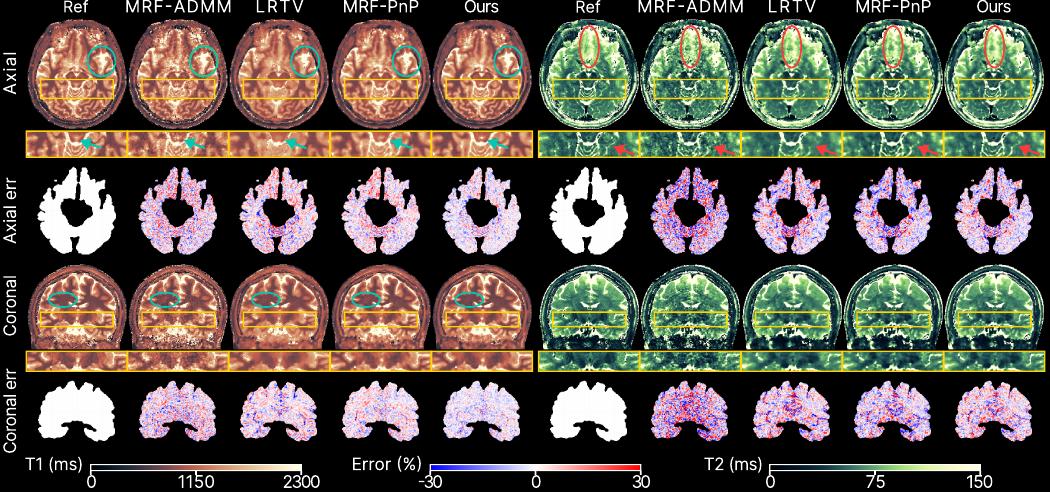}
\caption{Qualitative comparison at $R{=}8$ on a test subject, with T1 on the left half and
T2 on the right. Each half gives an axial map, its magnified strip and the percentage-error map,
then the same three rows for a coronal slice. Boxes outline the magnified strips; arrows, circles and ellipses mark the structures
discussed in the text.}
\label{fig:qualitative}
\end{figure*}

\subsubsection{1- Data Consistency Step ($\operatorname{prox}_f$).} 
Minimising $\mathcal{L}$ over $x$ enforces $k$-space data consistency via a linear system:
\begin{align}
&x^{k+1} = \operatorname{prox}_{f/(\mu_k+\gamma_k)}\left(\tfrac{\mu_k z^k +\gamma_k w^k {}-u^k}{\mu_k+\gamma_k}\right)
\\
&=(\mathcal{A}^H \mathcal{A} + (\mu_k + \gamma_k) I)^{-1} \left(\mathcal{A}^H y + \mu_k z^k + \gamma_k w^k {}- u^k\right) \nonumber
\end{align}
which can be solved efficiently in high precision using few $K_{\mathrm{cg}}$ iterations of the Conjugate Gradient (CG) method. To further accelerate the CG updates,
we employ a Toeplitz approximation for $\mathcal{A}^H\mathcal{A}$ operations~\cite{baron2018rapid}, using spatiotemporal Toeplitz kernels derived as appropriate for qMRI/MRF~\cite{tamir2017t2,Cao2021OptimizedMS}.

\subsubsection{2- Projection onto Bloch Manifold and Dual Update.}
Minimising $\mathcal{L}$ over $w$ isolates the nonlinear Bloch constraints. The proximal operator of an indicator function $\iota_{\mathcal{B}}$ is equivalent to the Euclidean projection onto the set $\mathcal{B}$, which is approximated by the MRF dictionary matching of~\eqref{eq:dictmatch}:
\begin{align}
q^{k+1} &=\mathrm{DM}(x^{k+1}+u^k/\gamma_k) \\
w^{k+1} &= B(q^{k+1})\approx \operatorname{prox}_{\iota_{\mathcal{B}}}(x^{k+1}+u^k/\gamma_k)
\end{align}
providing estimates of the tissue maps $q^{k+1}$ and their corresponding Bloch-driven TSMI $w^{k+1}$ at the current iteration. The dual variable is then updated by the usual ascent step
\begin{align}
u^{k+1} = u^k + \gamma_k\,(x^{k+1}-w^{k+1}).
\end{align}

\subsubsection{3- Denoising Image Prior.} Minimising $\mathcal{L}$ over $z$ isolates the regularising prior $g$,  giving the proximal update:
\begin{align}
z^{k} = \operatorname{prox}_{\sigma_k^2 g}(x^{k}),
\end{align}
with  $\sigma_k:=\sqrt{\lambda/\mu_k}$ defining the target denoising (shrinkage) level at iteration $k$.
In our PnP pipeline, this explicit proximal step is replaced by passing the volume patch-wise through the learned FM denoiser in \eqref{eq:denoiser}.
The FM denoiser's parameter $t_k$ inversely controls the denoising level at each iteration $k$. An FM denoiser at parameter $t$ is matched to the interpolant's noise scale $1-t$, which the path carries at signal scale $t$. We set the denoising level to their ratio, $\sigma_k=\sqrt{\lambda/\mu_k}:=(1-t_k)/t_k$. The flow time $t_k$ follows a monotonically increasing uniform schedule from $t_0 \in (0, 1)$ to $t_{K-1}{=}0.99$ over the $K$ outer iterations. Consequently, the penalty parameter $\mu_k = \lambda t_k^2 / (1 - t_k)^2$ increases across iterations. Further details on the denoising step are included  below:

\parhead{3(a) Patch processing.}
To maintain memory efficiency, the FM prior is trained on 3D spatial patches extracted from the TSMI volumes. During reconstruction, we employ a non-overlapping patch partition to minimise computational complexity, avoiding the cubic blowup in patch count incurred by dense overlapping schemes. To eliminate boundary artefacts associated with non-overlapping grids, we apply a uniform random spatial shift $(\Delta x, \Delta y, \Delta z) \in [-P/2, P/2]^3$ (where $P$ is the patch size) to the volume prior to patch extraction at each iteration. After patch-wise denoising, the patches are reassembled and shifted back. This random spatial shift acts as an inference-time data augmentation that effectively smooths patch boundaries over the algorithm  iterations without increasing computational overhead.

\parhead{3(b) Re-noising and Monte-Carlo averaging.}
To ensure the partly-reconstructed intermediate estimate $x^{k}$ matches the marginal data distribution along the flow path and to prevent distribution shift, we adopt a re-noising scheme with Monte-Carlo sampling~\cite{Martin2024PnPFlowPI}. For each patch $x_p$ of $x^{k}$ we draw $M_{\mathrm{MC}}$ re-noised copies $\tilde{x}_{p,m}=t_k x_p+(1-t_k)\varepsilon_{p,m}$ with $\varepsilon_{p,m}\sim\mathcal{N}(0,I)$, and average their one-step flow-endpoint estimates given by the denoiser~\eqref{eq:denoiser}
\begin{align}
z^{k}_p=\tfrac{1}{M_{\mathrm{MC}}}\sum_{m=1}^{M_{\mathrm{MC}}}\big[\tilde{x}_{p,m}+(1-t_k)\,v_\theta(\tilde{x}_{p,m},t_k)\big].
\end{align}

\begin{table*}[!t]
\centering
\small
\setlength{\tabcolsep}{5pt}
\begin{tabular}{l cccc cccc}
\toprule
 & \multicolumn{4}{c}{$R{=}8$} & \multicolumn{4}{c}{$R{=}4$} \\
\cmidrule(lr){2-5}\cmidrule(lr){6-9}
Variant
  & T1 MAPE\,$\downarrow$ & T2 MAPE\,$\downarrow$ & TSMI CD\,$\downarrow$ & Time\,$\downarrow$
  & T1 MAPE\,$\downarrow$ & T2 MAPE\,$\downarrow$ & TSMI CD\,$\downarrow$ & Time\,$\downarrow$ \\
 & (\%) & (\%) & ($\times10^{-3}$) & (s)
 & (\%) & (\%) & ($\times10^{-3}$) & (s) \\
\midrule

\rowcolor{gray!15}
\textbf{FlowQmap}
& \textbf{5.02}
& \textbf{6.91}
& \textbf{0.85}
& \textbf{235}
& \textbf{4.02}
& \textbf{5.64}
& \textbf{0.57}
& \textbf{234} \\

$-$\,Monte-Carlo averaging
& 5.52$_{\textcolor{deltaup}{(+0.51)}}$
& 7.51$_{\textcolor{deltaup}{(+0.60)}}$
& 1.01$_{\textcolor{deltaup}{(+20\%)}}$
& 125
& 4.45$_{\textcolor{deltaup}{(+0.44)}}$
& 6.19$_{\textcolor{deltaup}{(+0.55)}}$
& 0.69$_{\textcolor{deltaup}{(+21\%)}}$
& 124 \\

$+$\,Fixed $t{=}0.8$
& 5.42$_{\textcolor{deltaup}{(+0.40)}}$
& 8.31$_{\textcolor{deltaup}{(+1.39)}}$
& 1.10$_{\textcolor{deltaup}{(+30\%)}}$
& 238
& 5.02$_{\textcolor{deltaup}{(+1.00)}}$
& 10.25$_{\textcolor{deltaup}{(+4.61)}}$
& 1.14$_{\textcolor{deltaup}{(+99\%)}}$
& 236 \\

$-$\,in-loop DM
& 5.21$_{\textcolor{deltaup}{(+0.19)}}$
& 6.97$_{\textcolor{deltaup}{(+0.06)}}$
& 0.93$_{\textcolor{deltaup}{(+10\%)}}$
& 187
& 4.19$_{\textcolor{deltaup}{(+0.18)}}$
& 5.76$_{\textcolor{deltaup}{(+0.12)}}$
& 0.69$_{\textcolor{deltaup}{(+21\%)}}$
& 189 \\

$-$\,random spatial shift
& 5.20$_{\textcolor{deltaup}{(+0.18)}}$
& 7.03$_{\textcolor{deltaup}{(+0.12)}}$
& 0.89$_{\textcolor{deltaup}{(+5\%)}}$
& 234
& 4.10$_{\textcolor{deltaup}{(+0.09)}}$
& 5.70$_{\textcolor{deltaup}{(+0.06)}}$
& 0.60$_{\textcolor{deltaup}{(+4\%)}}$
& 234 \\

$+$\,patch overlap
& 4.94$_{\textcolor{deltadown}{(-0.08)}}$
& 6.83$_{\textcolor{deltadown}{(-0.08)}}$
& 0.82$_{\textcolor{deltadown}{(-3\%)}}$
& 773
& 3.95$_{\textcolor{deltadown}{(-0.07)}}$
& 5.58$_{\textcolor{deltadown}{(-0.07)}}$
& 0.56$_{\textcolor{deltadown}{(-3\%)}}$
& 784 \\

\bottomrule
\end{tabular}
\caption{Component ablation at $R{=}8$ and $R{=}4$, as means over the $11$ test
subjects. Each row changes one setting from the top FlowQmap row, where $-$ removes a
component and $+$ enables an alternative. Subscripts give each metric's change from
that top row, in absolute points for MAPE and relative for TSMI CD, with positive
worse.}
\label{tab:ablation}
\end{table*}

\begin{figure}[t]
\centering
\includegraphics[width=\columnwidth]{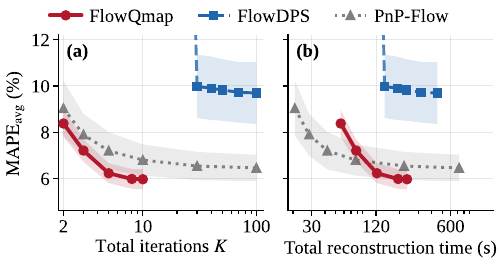}
\caption{Convergence of the three flow methods at $R{=}8$. Panels (a) and (b) plot final
$\mathrm{MAPE}_{\mathrm{avg}}$ against the iteration budget $K$ and against reconstruction time.
Each point is one complete reconstruction at that budget; the curves show the mean over the $11$
test subjects and shaded bands one standard deviation. FlowDPS diverges on some subjects for $K<30$.}
\label{fig:convergence}
\vspace{0.6em}
{\small
\setlength{\tabcolsep}{1.5pt}
\begin{tabular}{lccccccc}
\toprule
 & \multicolumn{3}{c}{Per-iteration (s)} & & & & \\
\cmidrule(lr){2-4}
Method & Denoise & DC & DM & $K$ & Time & $\mathrm{MAPE}_{\mathrm{avg}}$ & TSMI CD \\
 & & & & & (s)\,$\downarrow$ & (\%)\,$\downarrow$ & ($\times10^{-3}$)\,$\downarrow$ \\
\midrule
PnP-Flow          & 6.4  & 0.7 & --  & 100 & 722  & 6.45 & 1.04 \\
FlowDPS           & 1.3  & 3.1 & --  & 100 & 450  & 9.69 & 2.47 \\
\rowcolor{gray!15}\textbf{FlowQmap} & 12.4 & 4.4 & 5.2 & \textbf{10} & \textbf{234} & \textbf{5.96} & \textbf{0.85} \\
\bottomrule
\end{tabular}}
\captionof{table}{Per-iteration runtimes of the denoising, data-consistency, and
dictionary-matching steps, with the outer iterations $K$, total time, and final
$\mathrm{MAPE}_{\mathrm{avg}}$ and TSMI CD, for the three flow methods at $R{=}8$, averaged
over the $11$ test subjects. Each method runs at its own converged budget.}
\label{tab:runtime}
\end{figure}

\begin{figure}[t]
\centering
\includegraphics[width=\columnwidth]{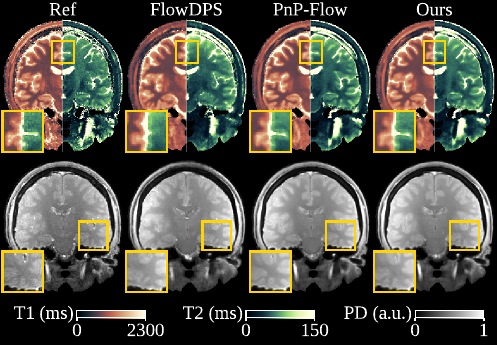}
\caption{Reconstructions of the three flow methods at $R{=}8$, with T1 (left) and T2 (right) in the top row and proton density below. All share one FM prior and differ only in the solver.}
\label{fig:flowprior}
\end{figure}

\section{Results}
\subsection{Experimental Settings}

\parhead{Datasets.}
We evaluate on a publicly available in-vivo 3D whole-brain MRF dataset of $11$
healthy subjects scanned on a $3$\,T GE Premier system with a $48$-channel receive coil at
$1\,\mathrm{mm}^3$ isotropic resolution ($256^3$ voxels)~\cite{schauman2025deep}. The transient-state
TGAS-SPI MRF sequence applies an inversion pulse and a variable
flip-angle train ($10$--$75^\circ$, TI/TE/TR${=}20/0.7/12$\,ms) over $L{=}500$ frames along
non-Cartesian 3D spiral trajectories~\cite{Cao2021OptimizedMS}. A densely sampled reference ($R{=}1$) uses $48$ readout
groups in a six-minute scan, and retrospectively retaining $12$ and $6$ of them gives
accelerations $R\in\{4,8\}$, the latter a sub-minute acquisition.
Reference T1/T2/PD maps and TSMIs, required for training and evaluation, are computed from the $R{=}1$ data under joint
$k$-space and Bloch consistency constraints~\cite{asslander2018low}. The dataset toolbox was used to derive density compensation, field-of-view adjustment, compression
to $10$ virtual coils, and coil-sensitivity estimation~\cite{schauman2025deep}.
Matching uses a Bloch dictionary of ${\sim}22$k atoms over
$(\mathrm{T1},\mathrm{T2})\in[20,5000]\times[10,4000]$\,ms, compressed in time by a singular value decomposition (SVD) from $L{=}500$ frames to
the $s{=}5$-channel low-rank TSMI subspace~\cite{McGivney2014SVDCF}. We use
leave-one-subject-out (LOSO) cross-validation. For each test subject,
the learned methods are trained on the other ten subjects, and all methods are scored on the test
subject and reported as mean$\pm$SD across the $11$ folds. All metrics are computed over a white-
and grey-matter mask $\mathcal{M}$ segmented from the reference maps with SynthSeg~\cite{BILLOT2023102789}.

\parhead{Evaluation Metrics.}
Over the mask $\mathcal{M}$, we report the mean absolute percentage error of the T1 and T2
maps, $\mathrm{MAPE}:=\mathbb{E}_{v\in\mathcal{M}}\,|\hat q_v-q_v|/|q_v|$, with $\hat q_v,q_v$ the
estimated and reference values at voxel $v$~\cite{armstrong2001principles}. We summarise the two with
$\mathrm{MAPE}_{\mathrm{avg}}:=\tfrac12(\mathrm{MAPE}_{\mathrm{T1}}+\mathrm{MAPE}_{\mathrm{T2}})$, the mean of the
T1 and T2 MAPE. For
the reconstructed TSMI we report its phase-invariant cosine distance (TSMI CD),
$\mathrm{CD}:=1-\mathbb{E}_{v\in\mathcal{M}}\,|\langle\hat{x}_v,x_v\rangle|/(\|\hat{x}_v\|_2\|x_v\|_2)$,
with $\hat{x}_v,x_v$ the estimated and reference TSMI at voxel $v$. We also report per-iteration and
total wall-clock reconstruction runtimes.

\parhead{Implementation Details.}
The prior is a 3D U-Net from the guided-diffusion
toolbox~\cite{3540261.3540933}, trained once per LOSO fold by conditional
optimal-transport flow matching~\cite{Lipman2022FlowMF} on reference TSMI patches of spatial size
$64^3$. The five complex subspace coefficients enter the network as ten real channels.
At reconstruction, \methodname runs $K{=}10$ outer iterations. The flow time advances from
$t_0{=}0.5$ to $0.99$ over these $K$ steps, and each iteration averages $M_{\mathrm{MC}}{=}10$
Monte-Carlo denoising samples and takes $5$ CG iterations for the data-consistency solve. The
Bloch-consistency weight $c{=}0.3$ and the time schedule are fixed across accelerations, and only the
prior weight $\lambda$ varies with $R$, from $10^{-6}$ at $R{=}8$ to $4{\times}10^{-7}$ at the
better-conditioned $R{=}4$.
Priors are trained on four NVIDIA GH200 GPUs, and every runtime is measured on one.

\subsection{Comparison with State-of-the-Art}

We compare \methodname against three families of baseline methods. Classical methods use no
learned component. SVD-MRF projects the adjoint reconstruction onto the dictionary
subspace~\cite{McGivney2014SVDCF}, and MRF-ADMM iterates $k$-space consistency with
dictionary matching and adds no spatial prior~\cite{asslander2018low}, whereas LLR~\cite{Cao2021OptimizedMS,lima2019sparsity} and low-rank-plus-total-variation
(LRTV)~\cite{Golbabaee2020CompressiveMQ} add spatial regularisation.
Supervised ARNet, an artefact-removal network inspired by earlier work~\cite{Fang2019DeepLF}, shares our prior's U-Net backbone and takes a CG reconstruction as input. It is trained end-to-end at each acceleration to map this aliased, acceleration-specific reconstruction to the reference TSMI, and dictionary matching recovers the tissue maps. Learned-prior
methods reconstruct with a pretrained prior. MRF-PnP enforces $k$-space consistency with a
TSMI Gaussian-denoiser prior at a fixed, tuned noise level~\cite{Fatania2022APA}, while
FlowDPS~\cite{Kim2025FlowDPSFP} and PnP-Flow~\cite{Martin2024PnPFlowPI} are generic
flow-based solvers without in-loop dictionary matching. We tune the data-consistency step size of both at each acceleration on the same subject, s11, that fixes our own operating point, report each at its best setting, and freeze every setting across all folds. See the supplementary material for the full sweep experiment and for the comparison without s11.

\parhead{Quantitative Results.}
Table~\ref{tab:main} reports the comparison at $R{=}8$ and $R{=}4$, as mean$\pm$SD over the
$11$ test subjects.
We draw three
observations from this:
(1)~\methodname{} outperforms all evaluated baselines, with the $\mathrm{MAPE}_{\mathrm{avg}}$ gap widening against MRF-PnP, which uses a learned single-level Gaussian denoising prior, against LLR and LRTV, which use classical regularisation, and against SVD-MRF and MRF-ADMM, which use no spatial prior.
(2)~FlowDPS and PnP-Flow share our FM prior but perform worse, which we attribute to their solvers as a whole, with shallow, imprecise $k$-space
data-consistency updates and no in-loop Bloch constraint.
(3)~\methodname{} also outperforms the supervised ARNet, by a narrower margin. ARNet is moreover
retrained for each acceleration, whereas \methodname{} reconstructs both from the same checkpoint.
A paired Wilcoxon signed-rank test finds
every gain significant at $p<0.05$, with the
per-tissue and per-subject breakdown in the Additional Quantitative Results section of the
supplementary material.

\parhead{Qualitative Results.}
Figure~\ref{fig:qualitative} marks where the methods separate. The teal arrow indicates
the cerebral aqueduct, the narrowest fluid channel in the slice, which only \methodname{} recovers
at reference contrast while MRF-PnP halves it and LRTV erases it. The teal circle marks the left
Sylvian fissure, where LRTV and MRF-PnP leave isolated specks in the fluid and blunt the branching
outline. The red ellipse encloses the paired gyri recti, which stay separate in the reference and
\methodname{} but merge into one rounded mass in LRTV. \methodname{} leaves the faintest error maps
throughout.

\parhead{Convergence and efficiency.}
Figure~\ref{fig:convergence} compares the runtime versus mapping errors for the three flow methods
using a shared FM prior. Table~\ref{tab:runtime} details the per-iteration computational
cost of \methodname{} across its three core steps, data consistency (DC),
denoising and DM,
compared to other flow methods. 
Figure~\ref{fig:convergence} shows that \methodname{} achieves rapid convergence in only 5–10 iterations, whereas the baselines run an order of magnitude more iterations and yet settle
at higher
errors.
This disparity arises from the solvers as a whole. In particular,
shallow data-consistency updates (one gradient-descent step per iteration for PnP-Flow; three for FlowDPS), standard in natural image restoration tasks, prove inadequate for MRF due to its highly ill-conditioned forward operator. Consequently, baseline methods require an excessive number of outer iterations $K$, which severely multiplies the cost of their internal patch-denoising loops and leads to higher overall runtimes.
In contrast, the operator splitting in \methodname{} isolates the data-fidelity term, $\operatorname{prox}_f$, solving it with higher precision via inner CG iterations. While this incurs a minor per-iteration overhead (Table~\ref{tab:runtime}), it accelerates global convergence and minimises total runtime.
FlowDPS further struggles because it initialises from pure noise rather than the CG-based estimate in \methodname{} or the adjoint solution in PnP-Flow, leading to high reconstruction errors when $K{<}30$. Additionally, FlowDPS relies on single-step denoising without Monte-Carlo averaging, which is fast but less accurate than other baselines.
Figure~\ref{fig:flowprior} shows qualitative comparisons between these flow methods.
Baselines
reconstruct the zoomed structures incorrectly, while \methodname{} recovers them.

\subsection{Ablation Study}

Table~\ref{tab:ablation} presents the component-wise ablation results at
$R{=}8$ and $R{=}4$. Each variant modifies a single component of the full
\methodname configuration while keeping all other settings unchanged. For
each acceleration factor, we use the same prior weight as in the main
experiments.

\parhead{Ablation on Monte-Carlo averaging.}
Averaging several draws of the FM denoiser reduces both the mapping and the TSMI errors.
Each draw re-noises the patch independently, so a single draw ($M_{\mathrm{MC}}{=}1$) gives a high-variance
estimate of the posterior mean and worsens every metric, raising the TSMI CD by around
$20\%$ at both accelerations. Ten draws remove most of this variance, at roughly twice
the cost.

\parhead{Ablation on the flow-time schedule.}
The flow time can ramp across iterations or remain fixed. We ramp it linearly from
$t_0{=}0.5$ towards the clean end. A constant $t{=}0.8$ is worse on T1 and far worse on
the harder T2 map. At $R{=}8$ it raises the T1 and T2 MAPE by $8\%$ and $20\%$ of their values
and the TSMI CD by $30\%$, and at $R{=}4$ by $25\%$, $82\%$ and $99\%$. As for the ramping schedule, the starting point $t_0$ matters far less. Accuracy holds across a
wide range of starts and degrades sharply only as $t_0$ nears the clean end, where the denoiser
sees too little noise to correct the iterate. The full sweep is in the supplementary
material.

\parhead{Ablation on dictionary matching.}
Dictionary matching projects each TSMI estimate onto the Bloch manifold at every
iteration, so it acts most directly on the TSMI CD. Removing it raises the TSMI CD by
$10\%$ at $R{=}8$ and $21\%$ at $R{=}4$, and the mapping errors rise as well. A sweep of
the Bloch-consistency weight $c$ in the supplementary material shows the TSMI CD
falling by about $10\%$ as $c$ grows from $0.01$ to $0.3$.

\parhead{Ablation on patch sampling.}
A random spatial shift of the patch grid at each iteration suppresses artefacts at patch
boundaries and lowers the TSMI CD by about $5\%$ at $R{=}8$. We tile without overlap. A
half-patch overlap ($32^3$ stride) lowers the TSMI CD by only $3\%$ and roughly triples
the runtime.

\FloatBarrier   %
\section{Conclusion}
Task-specific MRF networks entangle the forward operator with the image prior and must be
retrained for each acquisition setting. We introduced \methodname{}, a
flow-matching framework that instead trains a single unconditional patch-wise 3D prior and
couples it to the MRF physics only at inference. An operator-splitting solver enforces
nonlinear Bloch constraints and subject-specific $k$-space
consistency each iteration.
Evaluated on in-vivo whole-brain 3D MRF data, \methodname{}
outperforms established MRF baselines in quantitative mapping accuracy.
It also improves reconstruction fidelity over off-the-shelf flow-based methods while substantially reducing runtime, demonstrating the benefit of tailoring generative models to the specialised physics of MRF.
Our evaluation was limited to a single-site healthy brain cohort, one transient-state sequence, and one trajectory design. Extending the method to other scanners, sequences, and pathologies requires dedicated data, retraining, and clinical validation, beyond the scope of this work.

\section*{Acknowledgments}
The authors acknowledge the use of resources provided by the Isambard-AI National AI Research Resource
(AIRR)~\cite{mcintoshsmith2024isambard}. Isambard-AI is operated by the University of Bristol and is funded by the UK
Government's Department for Business, Innovation, Science and Trade (DBIST) via UK Research and Innovation; and the
Science and Technology Facilities Council [ST/AIRR/I-A-I/1023]. MG acknowledges support from EPSRC
grant EP/X001091/1.

{\small\bibliography{flowqmap}}

\end{document}


\setcounter{page}{10}  %
\maketitle

\tableofcontents

\section{Implementation Details}

\parhead{Acquisition.} The in-vivo data use the TGAS-SPI MRF
sequence~\cite{Cao2021OptimizedMS} on a $3$\,T GE Premier scanner with a $48$-channel
receive coil, at $1\,\mathrm{mm}^3$ isotropic resolution reconstructed to $256^3$ voxels~\cite{schauman2025deep}.
The densely sampled ($R{=}1$) protocol acquires $48$ spiral readout groups in a six-minute
scan, each an inversion pulse followed by a variable flip-angle train
($10$--$75^\circ$; $\mathrm{TI/TE/TR}{=}20/0.7/12$\,ms) over $L{=}500$ time frames. Reference
maps are obtained from the $R{=}1$ data by low-rank alternating direction method of
multipliers (ADMM) reconstruction enforcing joint $k$-space and
Bloch consistency~\cite{asslander2018low}. Accelerations retain six of the $48$
groups at $R{=}8$ and twelve at $R{=}4$, and tissue masks are produced by the
learned segmentation network SynthSeg~\cite{BILLOT2023102789} on the reference maps.

\begin{table}[!t]
\centering
\small
\setlength{\tabcolsep}{4pt}
\begin{tabular}{llccc}
\toprule
Parameter & Value & $\mathrm{MAPE}_{\mathrm{avg}}$ & TSMI CD & Time \\
 & & (\%)\,$\downarrow$ & ($\times10^{-3}$)\,$\downarrow$ & (s)\,$\downarrow$ \\
\midrule
\multirow{5}{*}{$c$}
  & $0.01$ & $5.35$ & $0.76$ & $243$ \\
  & $0.1$  & $5.32$ & $0.71$ & $243$ \\
  & $\mathbf{0.3}$ & $\mathbf{5.31}$ & $\mathbf{0.68}$ & $\mathbf{244}$ \\
  & $0.5$  & $5.33$ & $0.68$ & $244$ \\
  & $1.0$  & $5.43$ & $0.69$ & $234$ \\
\midrule
\multirow{5}{*}{$\lambda$}
  & $5\times10^{-7}$    & $5.45$ & $0.72$ & $239$ \\
  & $7.5\times10^{-7}$  & $5.34$ & $0.69$ & $237$ \\
  & $\mathbf{10^{-6}}$  & $\mathbf{5.31}$ & $\mathbf{0.68}$ & $\mathbf{244}$ \\
  & $1.89\times10^{-6}$ & $5.36$ & $0.70$ & $234$ \\
  & $3.77\times10^{-6}$ & $5.59$ & $0.77$ & $234$ \\
\midrule
\multirow{3}{*}{$M_{\mathrm{MC}}$}
  & $5$  & $5.37$ & $0.70$ & $172$ \\
  & $\mathbf{10}$ & $\mathbf{5.31}$ & $\mathbf{0.68}$ & $\mathbf{244}$ \\
  & $20$ & $5.28$ & $0.67$ & $373$ \\
\midrule
\multirow{10}{*}{$t_0$}
  & $0.2$ & $5.41$ & $0.72$ & $233$ \\
  & $0.3$ & $5.37$ & $0.70$ & $234$ \\
  & $0.4$ & $5.34$ & $0.69$ & $244$ \\
  & $\mathbf{0.5}$ & $\mathbf{5.31}$ & $\mathbf{0.68}$ & $\mathbf{244}$ \\
  & $0.6$ & $5.30$ & $0.68$ & $240$ \\
  & $0.7$ & $5.30$ & $0.68$ & $234$ \\
  & $0.8$ & $5.31$ & $0.68$ & $241$ \\
  & $0.85$ & $5.33$ & $0.69$ & $231$ \\
  & $0.9$ & $5.42$ & $0.71$ & $230$ \\
  & $0.95$ & $6.00$ & $0.85$ & $232$ \\
\midrule
\multirow{3}{*}{$K$}
  & $\mathbf{10}$ & $\mathbf{5.31}$ & $\mathbf{0.68}$ & $\mathbf{244}$ \\
  & $20$ & $5.31$ & $0.68$ & $456$ \\
  & $30$ & $5.36$ & $0.69$ & $701$ \\
\midrule
\multirow{3}{*}{$K_{\mathrm{cg}}$}
  & $3$ & $5.34$ & $0.69$ & $220$ \\
  & $\mathbf{5}$ & $\mathbf{5.31}$ & $\mathbf{0.68}$ & $\mathbf{244}$ \\
  & $10$ & $5.32$ & $0.69$ & $265$ \\
\midrule
\rowcolor{gray!15} \multicolumn{2}{l}{\textbf{Default}} & \textbf{5.31} & \textbf{0.68} & \textbf{244} \\
\bottomrule
\end{tabular}
\caption{Hyperparameter sensitivity of \methodname{} at $R{=}8$ on subject s11. Each sweep changes one parameter:
the Bloch-consistency weight $c$, prior weight $\lambda$, Monte-Carlo samples $M_{\mathrm{MC}}$,
schedule start $t_0$, outer iterations $K$ or CG iterations $K_{\mathrm{cg}}$.
\textbf{Bold}: the default.}
\label{tab:param}
\end{table}

\begin{table}[t]
\centering
\begin{tabular}{l l r r}
\toprule
Baseline & Step size & $\mathrm{MAPE}_{\mathrm{avg}}$ & TSMI CD \\
 & & (\%)\,$\downarrow$ & ($\times10^{-3}$)\,$\downarrow$ \\
\midrule
\multicolumn{4}{l}{\textit{$R{=}8$, subject s11}} \\
\multirow{5}{*}{FlowDPS}
  & $10^{3}$          & $16.64$ & $6.51$ \\
  & $2{\times}10^{3}$ & $10.43$ & $2.97$ \\
  & $3{\times}10^{3}$ & $9.20$  & $2.28$ \\
  & \cellcolor{gray!15}$\mathbf{5{\times}10^{3}}$ & \cellcolor{gray!15}$\mathbf{8.19}$ & \cellcolor{gray!15}$\mathbf{1.77}$ \\
  & $10^{4}$          & \multicolumn{2}{c}{\textit{diverged}} \\
\midrule
\multirow{4}{*}{PnP-Flow}
  & $10^{4}$          & $10.13$ & $2.82$ \\
  & $3{\times}10^{4}$ & $6.72$  & $1.15$ \\
  & \cellcolor{gray!15}$\mathbf{10^{5}}$ & \cellcolor{gray!15}$\mathbf{5.62}$ & \cellcolor{gray!15}$\mathbf{0.79}$ \\
  & $2{\times}10^{5}$ & \multicolumn{2}{c}{\textit{diverged}} \\
\midrule
\multicolumn{4}{l}{\textit{$R{=}4$, subject s11}} \\
\multirow{5}{*}{FlowDPS}
  & $10^{3}$          & $15.96$ & $6.11$ \\
  & $2{\times}10^{3}$ & $10.13$ & $2.80$ \\
  & $3{\times}10^{3}$ & $8.93$  & $2.14$ \\
  & \cellcolor{gray!15}$\mathbf{5{\times}10^{3}}$ & \cellcolor{gray!15}$\mathbf{7.90}$ & \cellcolor{gray!15}$\mathbf{1.63}$ \\
  & $10^{4}$          & \multicolumn{2}{c}{\textit{diverged}} \\
\midrule
\multirow{4}{*}{PnP-Flow}
  & $10^{4}$          & $9.75$ & $2.62$ \\
  & $3{\times}10^{4}$ & $6.41$ & $1.05$ \\
  & \cellcolor{gray!15}$\mathbf{10^{5}}$ & \cellcolor{gray!15}$\mathbf{4.82}$ & \cellcolor{gray!15}$\mathbf{0.59}$ \\
  & $2{\times}10^{5}$ & \multicolumn{2}{c}{\textit{diverged}} \\
\bottomrule
\end{tabular}

\caption{Data-consistency step size of FlowDPS and PnP-Flow on subject s11, both at their converged budget of $100$
iterations (Table~\ref{tab:convergence}). Shaded: the step size used in the main paper.}
\label{tab:baseline-tuning}
\end{table}

\begin{table*}[!t]
\centering
\small
\setlength{\tabcolsep}{3pt}
\begin{tabular}{l cccc cccc}
\toprule
 & \multicolumn{4}{c}{$R{=}8$} & \multicolumn{4}{c}{$R{=}4$} \\
\cmidrule(lr){2-5}\cmidrule(lr){6-9}
 & \multicolumn{2}{c}{WM} & \multicolumn{2}{c}{GM} & \multicolumn{2}{c}{WM} & \multicolumn{2}{c}{GM} \\
\cmidrule(lr){2-3}\cmidrule(lr){4-5}\cmidrule(lr){6-7}\cmidrule(lr){8-9}
Method & MAPE & RMSE & MAPE & RMSE & MAPE & RMSE & MAPE & RMSE \\
\midrule
\multicolumn{9}{l}{\textit{T1}} \\
SVD-MRF & $15.43_{\pm1.03}$ & $170.9_{\pm9.1}$ & $14.60_{\pm0.87}$ & $256.9_{\pm17.8}$ & $9.43_{\pm0.68}$ & $107.1_{\pm6.5}$ & $9.72_{\pm0.59}$ & $169.2_{\pm11.7}$ \\
MRF-ADMM & $7.46_{\pm0.57}$ & $83.6_{\pm5.9}$ & $7.94_{\pm0.58}$ & $136.1_{\pm11.1}$ & $5.10_{\pm0.42}$ & $58.9_{\pm4.5}$ & $5.80_{\pm0.46}$ & $101.7_{\pm8.8}$ \\
LLR & $9.22_{\pm0.53}$ & $97.4_{\pm4.7}$ & $7.72_{\pm0.65}$ & $131.1_{\pm11.8}$ & $6.20_{\pm0.38}$ & $67.5_{\pm3.4}$ & $5.86_{\pm0.48}$ & $99.6_{\pm8.7}$ \\
LRTV & $6.23_{\pm0.40}$ & $71.9_{\pm4.6}$ & $6.78_{\pm0.47}$ & $114.7_{\pm9.8}$ & $4.45_{\pm0.32}$ & $52.2_{\pm3.5}$ & $5.22_{\pm0.39}$ & $91.2_{\pm8.4}$ \\
ARNet & $4.99_{\pm0.46}$ & $58.6_{\pm4.7}$ & $6.10_{\pm0.46}$ & $104.7_{\pm9.9}$ & $3.94_{\pm0.30}$ & $46.1_{\pm3.2}$ & $4.70_{\pm0.34}$ & $80.6_{\pm6.7}$ \\
MRF-PnP & $5.08_{\pm0.39}$ & $59.0_{\pm4.5}$ & $\underline{5.91}_{\pm0.38}$ & $\underline{100.0}_{\pm7.7}$ & $\underline{3.86}_{\pm0.28}$ & $\underline{45.3}_{\pm3.2}$ & $\underline{4.63}_{\pm0.31}$ & $\underline{78.9}_{\pm6.1}$ \\
FlowDPS & $7.77_{\pm1.21}$ & $101.0_{\pm17.7}$ & $10.17_{\pm1.87}$ & $177.3_{\pm34.1}$ & $7.49_{\pm1.16}$ & $96.4_{\pm17.1}$ & $9.82_{\pm1.85}$ & $170.4_{\pm33.9}$ \\
PnP-Flow & $\underline{4.84}_{\pm0.48}$ & $\underline{58.4}_{\pm5.8}$ & $6.13_{\pm0.93}$ & $106.0_{\pm19.0}$ & $4.38_{\pm0.52}$ & $52.8_{\pm6.5}$ & $5.60_{\pm1.04}$ & $97.3_{\pm20.8}$ \\
\rowcolor{gray!15}\textbf{FlowQmap} & $\mathbf{4.46}_{\pm0.39}$ & $\mathbf{53.2}_{\pm4.3}$ & $\mathbf{5.46}_{\pm0.57}$ & $\mathbf{94.3}_{\pm12.2}$ & $\mathbf{3.61}_{\pm0.31}$ & $\mathbf{42.7}_{\pm3.4}$ & $\mathbf{4.34}_{\pm0.43}$ & $\mathbf{75.5}_{\pm9.3}$ \\
\midrule
\multicolumn{9}{l}{\textit{T2}} \\
SVD-MRF & $29.30_{\pm2.23}$ & $28.1_{\pm3.1}$ & $29.55_{\pm2.28}$ & $50.3_{\pm8.3}$ & $15.33_{\pm1.24}$ & $13.6_{\pm1.3}$ & $16.09_{\pm1.17}$ & $20.9_{\pm3.1}$ \\
MRF-ADMM & $11.10_{\pm1.02}$ & $9.3_{\pm0.9}$ & $11.71_{\pm0.96}$ & $13.1_{\pm1.7}$ & $7.30_{\pm0.72}$ & $6.1_{\pm0.6}$ & $8.09_{\pm0.71}$ & $9.1_{\pm1.2}$ \\
LLR & $7.31_{\pm0.69}$ & $6.0_{\pm0.5}$ & $8.17_{\pm0.66}$ & $9.0_{\pm0.9}$ & $5.67_{\pm0.45}$ & $4.7_{\pm0.4}$ & $6.35_{\pm0.49}$ & $6.9_{\pm0.7}$ \\
LRTV & $6.93_{\pm0.61}$ & $5.8_{\pm0.5}$ & $8.22_{\pm0.59}$ & $9.4_{\pm1.3}$ & $5.58_{\pm0.48}$ & $4.6_{\pm0.4}$ & $6.56_{\pm0.48}$ & $7.3_{\pm0.7}$ \\
ARNet & $\underline{6.35}_{\pm0.60}$ & $\underline{5.3}_{\pm0.5}$ & $\underline{7.89}_{\pm0.67}$ & $\underline{8.6}_{\pm0.9}$ & $5.25_{\pm0.50}$ & $4.4_{\pm0.4}$ & $\underline{6.25}_{\pm0.51}$ & $\underline{6.7}_{\pm0.7}$ \\
MRF-PnP & $6.70_{\pm0.54}$ & $5.7_{\pm0.5}$ & $8.83_{\pm0.72}$ & $9.8_{\pm1.0}$ & $\underline{5.19}_{\pm0.40}$ & $\underline{4.4}_{\pm0.4}$ & $6.54_{\pm0.49}$ & $7.2_{\pm0.7}$ \\
FlowDPS & $8.37_{\pm0.94}$ & $7.5_{\pm0.9}$ & $11.80_{\pm1.64}$ & $15.7_{\pm3.0}$ & $8.20_{\pm0.94}$ & $7.3_{\pm0.9}$ & $11.38_{\pm1.58}$ & $14.6_{\pm2.6}$ \\
PnP-Flow & $6.51_{\pm0.50}$ & $5.6_{\pm0.5}$ & $8.01_{\pm0.65}$ & $9.2_{\pm1.0}$ & $5.76_{\pm0.59}$ & $5.0_{\pm0.5}$ & $7.05_{\pm0.74}$ & $8.0_{\pm1.0}$ \\
\rowcolor{gray!15}\textbf{FlowQmap} & $\mathbf{6.22}_{\pm0.45}$ & $\mathbf{5.3}_{\pm0.5}$ & $\mathbf{7.46}_{\pm0.54}$ & $\mathbf{8.3}_{\pm0.9}$ & $\mathbf{5.14}_{\pm0.42}$ & $\mathbf{4.4}_{\pm0.4}$ & $\mathbf{6.04}_{\pm0.45}$ & $\mathbf{6.7}_{\pm0.7}$ \\
\bottomrule
\end{tabular}
\caption{T1 and T2 errors in white matter (WM) and grey matter (GM) separately, as mean$\pm$SD over the $11$ test subjects. MAPE in \%, root-mean-square error (RMSE) in ms. \textbf{Best} and \underline{second best} per column of each map.}
\label{tab:pertissue}
\end{table*}

\begin{table*}[t]
\centering
\small
\setlength{\tabcolsep}{5pt}
\begin{tabular}{ll ccc c ccc}
\toprule
 & & \multicolumn{3}{c}{$R{=}8$} & & \multicolumn{3}{c}{$R{=}4$} \\
\cmidrule(lr){3-5}\cmidrule(lr){7-9}
Type & Baseline & T1 MAPE & T2 MAPE & TSMI CD & & T1 MAPE & T2 MAPE & TSMI CD \\
\midrule
\multirow{4}{*}{Classical}
  & SVD-MRF  & \textbf{$<$.001} & \textbf{$<$.001} & \textbf{$<$.001} & & \textbf{$<$.001} & \textbf{$<$.001} & \textbf{$<$.001} \\
  & MRF-ADMM & \textbf{$<$.001} & \textbf{$<$.001} & \textbf{$<$.001} & & \textbf{$<$.001} & \textbf{$<$.001} & \textbf{$<$.001} \\
  & LLR      & \textbf{$<$.001} & \textbf{$<$.001} & \textbf{$<$.001} & & \textbf{$<$.001} & \textbf{$<$.001} & \textbf{$<$.001} \\
  & LRTV     & \textbf{$<$.001} & \textbf{$<$.001} & \textbf{$<$.001} & & \textbf{$<$.001} & \textbf{$<$.001} & \textbf{$<$.001} \\
\midrule
Supervised
  & ARNet    & \textbf{$<$.001} & \textbf{.014}    & \textbf{$<$.001} & & \textbf{$<$.001} & \textbf{.005}    & \textbf{$<$.001} \\
\midrule
\multirow{3}{*}{Learned-prior}
  & MRF-PnP  & \textbf{.003}    & \textbf{$<$.001} & \textbf{$<$.001} & & \textbf{.005}    & \textbf{.002}    & \textbf{$<$.001} \\
  & FlowDPS  & \textbf{$<$.001} & \textbf{$<$.001} & \textbf{$<$.001} & & \textbf{$<$.001} & \textbf{$<$.001} & \textbf{$<$.001} \\
  & PnP-Flow & \textbf{$<$.001} & \textbf{$<$.001} & \textbf{$<$.001} & & \textbf{$<$.001} & \textbf{$<$.001} & \textbf{$<$.001} \\
\bottomrule
\end{tabular}
\caption{Paired two-sided Wilcoxon signed-rank $p$-values of \methodname{} against each baseline over
the $11$ test subjects. \textbf{Bold}: $p<0.05$.}
\label{tab:wilcoxon}
\end{table*}

\begin{table}[t]
\centering
\begin{tabular}{l cc}
\toprule
Method & $R{=}8$ & $R{=}4$ \\
\midrule
SVD-MRF & $14.83_{\pm0.82}$ & $8.81_{\pm0.55}$ \\
MRF-ADMM & $6.98_{\pm0.50}$ & $4.94_{\pm0.38}$ \\
LLR & $7.13_{\pm0.44}$ & $5.01_{\pm0.33}$ \\
LRTV & $4.44_{\pm0.28}$ & $3.45_{\pm0.22}$ \\
ARNet & $4.12_{\pm0.36}$ & $3.46_{\pm0.26}$ \\
MRF-PnP & $4.27_{\pm0.27}$ & $\underline{3.43}_{\pm0.21}$ \\
FlowDPS & $5.29_{\pm0.81}$ & $5.18_{\pm0.80}$ \\
PnP-Flow & $\underline{3.99}_{\pm0.38}$ & $3.67_{\pm0.42}$ \\
\rowcolor{gray!15}\textbf{FlowQmap} & $\mathbf{3.73}_{\pm0.27}$ & $\mathbf{3.21}_{\pm0.23}$ \\
\bottomrule
\end{tabular}
\caption{Proton density (PD) MAPE (\%) in WM and GM, as mean$\pm$SD over the $11$ test subjects. PD is known
only up to a global scale, so each PD map is first scaled to the reference by one least-squares factor.
\textbf{Best} and \underline{second best} per column.}
\label{tab:pd}
\end{table}

\begin{table}[t]
\centering
\begin{tabular}{ll ccc}
\toprule
Method & $K$ & $\mathrm{MAPE}_{\mathrm{avg}}$ & TSMI CD & Time \\
 & & (\%)\,$\downarrow$ & ($\times10^{-3}$)\,$\downarrow$ & (s)\,$\downarrow$ \\
\midrule
\multirow{5}{*}{\methodname{}}
  & $2$  & $8.38_{\pm0.58}$ & $3.24_{\pm0.49}$ & $56_{\pm1}$ \\
  & $3$  & $7.20_{\pm0.48}$ & $1.81_{\pm0.26}$ & $78_{\pm1}$ \\
  & $5$  & $6.22_{\pm0.43}$ & $0.97_{\pm0.13}$ & $122_{\pm1}$ \\
  & $8$  & $5.98_{\pm0.43}$ & $0.85_{\pm0.13}$ & $193_{\pm10}$ \\
  & \cellcolor{gray!15}$\mathbf{10}$ & \cellcolor{gray!15}$\mathbf{5.96}_{\pm0.44}$ & \cellcolor{gray!15}$\mathbf{0.85}_{\pm0.13}$ & \cellcolor{gray!15}$\mathbf{234}_{\pm5}$ \\
\midrule
\multirow{6}{*}{PnP-Flow}
  & $2$   & $9.03_{\pm1.18}$ & $2.07_{\pm0.53}$ & $21_{\pm1}$ \\
  & $3$   & $7.89_{\pm0.90}$ & $1.59_{\pm0.37}$ & $28_{\pm1}$ \\
  & $5$   & $7.20_{\pm0.81}$ & $1.32_{\pm0.33}$ & $42_{\pm1}$ \\
  & $10$  & $6.80_{\pm0.67}$ & $1.17_{\pm0.26}$ & $77_{\pm1}$ \\
  & $30$  & $6.54_{\pm0.61}$ & $1.07_{\pm0.23}$ & $220_{\pm5}$ \\
  & $100$ & $6.45_{\pm0.57}$ & $1.04_{\pm0.22}$ & $722_{\pm10}$ \\
\midrule
\multirow{5}{*}{FlowDPS}
  & $30$  & $9.98_{\pm1.37}$ & $2.62_{\pm0.79}$ & $144_{\pm1}$ \\
  & $40$  & $9.90_{\pm1.37}$ & $2.57_{\pm0.78}$ & $189_{\pm2}$ \\
  & $50$  & $9.82_{\pm1.33}$ & $2.53_{\pm0.76}$ & $231_{\pm2}$ \\
  & $70$  & $9.72_{\pm1.31}$ & $2.48_{\pm0.75}$ & $317_{\pm2}$ \\
  & $100$ & $9.69_{\pm1.34}$ & $2.47_{\pm0.77}$ & $450_{\pm5}$ \\
\bottomrule
\end{tabular}

\caption{Parameter study of the outer-iteration budget $K$ for the three flow methods at $R{=}8$, as mean$\pm$SD over the $11$ test subjects. Shaded: $K{=}10$, used in the main paper.}
\label{tab:convergence}
\end{table}

\begin{table*}[t]
\centering
\begin{tabular}{lccccc>{\columncolor{gray!15}}c}
\toprule
Subject & LRTV & MRF-PnP & ARNet & FlowDPS & PnP-Flow & \methodname{} \\
\midrule
s0  & 7.54 & 7.14 & 7.14 & 11.28 & 7.27 & \textbf{6.41} \\
s2  & 6.20 & 5.77 & 5.47 & 8.85  & 5.77 & \textbf{5.30} \\
s3  & 7.44 & 7.01 & 6.65 & 9.58  & 6.55 & \textbf{6.10} \\
s4  & 6.92 & 6.67 & 6.13 & 8.31  & 6.11 & \textbf{5.75} \\
s5  & 6.51 & 6.21 & 5.86 & 8.26  & 5.64 & \textbf{5.34} \\
s6  & 7.54 & 7.26 & 6.66 & 10.21 & 6.73 & \textbf{6.23} \\
s7  & 7.55 & 7.26 & 6.73 & 9.58  & 6.86 & \textbf{6.44} \\
s8  & 7.17 & 6.62 & 6.49 & 9.82  & 6.44 & \textbf{6.03} \\
s9  & 7.72 & 7.26 & 6.81 & 9.69  & 6.75 & \textbf{6.34} \\
s10 & 6.97 & 6.41 & 6.94 & 12.85 & 7.25 & \textbf{6.37} \\
s11 & 6.43 & 6.22 & 5.62 & 8.19  & 5.62 & \textbf{5.31} \\
\midrule
Mean & $7.09_{\pm0.50}$ & $6.71_{\pm0.49}$ & $6.41_{\pm0.53}$ & $9.69_{\pm1.34}$ & $6.45_{\pm0.57}$ & $\mathbf{5.96}_{\pm0.44}$ \\
\bottomrule
\end{tabular}
\caption{$\mathrm{MAPE}_{\mathrm{avg}}$ (\%) of each test subject at $R{=}8$, with the mean$\pm$SD in the last row.
Best per row in \textbf{bold}.}
\label{tab:persubject_r8}
\end{table*}

\parhead{Forward operator and dictionary.} Preprocessing compresses the receive array to
$10$ virtual coils and estimates coil sensitivity profiles~\cite{schauman2025deep}. The forward operator $\mathcal{A}$ composes
these with a non-uniform Fourier transform and an SVD temporal compression from $L{=}500$ frames to
$s{=}5$ subspace coefficients. $\mathcal{A}^{H}\mathcal{A}$ uses a Toeplitz approximation with
spatiotemporal kernels. The Bloch dictionary holds ${\sim}22$k atoms spanning $(\mathrm{T1},\mathrm{T2})\in[20,5000]\times[10,4000]$\,ms.
Every method reconstructs a time-series of magnetisation images (TSMI) with this operator and these kernels, and the same dictionary
matching converts it into the T1 and T2 maps we evaluate.

\parhead{Baseline configurations.} As in our method, patch-wise iterative baselines
denoise non-overlapping $64^3$ patches under a random spatial shift ($\mathcal{U}([-32,32]^3)$).
Every CG data-consistency solve terminates at relative residual $10^{-5}$ or $K_{\mathrm{cg}}$
iterations.
\begin{enumerate}
\item SVD-MRF~\cite{McGivney2014SVDCF} matches the adjoint reconstruction
$\mathcal{A}^{H}y$ to the dictionary.
\item MRF-ADMM~\cite{asslander2018low} enforces
$k$-space and Bloch consistency with no spatial prior ($K{=}10$ outer iterations,
$K_{\mathrm{cg}}{=}5$ CG iterations per outer iteration and $10$ for the initialisation).
\item LLR~\cite{Cao2021OptimizedMS} and
LRTV~\cite{Golbabaee2020CompressiveMQ} add locally low-rank and low-rank-plus-total-variation
spatial priors solved by $60$ fast iterative shrinkage-thresholding iterations.
\item ARNet, a supervised artefact-removal network inspired by earlier work~\cite{Fang2019DeepLF}, maps the
aliased TSMI after $20$ CG iterations to the reference TSMI.
We train it on $64^3$ patches with Adam at learning rate $10^{-4}$ and batch $5$, and apply it at
inference on stride-$32$ overlapping patches. It must be retrained for each $R$.
\item MRF-PnP~\cite{Fatania2022APA} is a
PnP ADMM method whose Gaussian denoiser is shared across accelerations
($K_{\mathrm{cg}}{=}10$; $K{=}10$ with penalty $\rho{=}10^{-5}$ at $R{=}8$, and $K{=}5$ with
$\rho{=}7.5{\times}10^{-6}$ at $R{=}4$).
Its denoiser is a 3D DRUNet~\cite{zhang2022dpir}, trained in each LOSO fold on $64^3$ TSMI patches with
Gaussian noise of a single standard deviation, $0.025$.
\item FlowDPS~\cite{Kim2025FlowDPSFP} and PnP-Flow~\cite{Martin2024PnPFlowPI} reuse
our unconditional flow-matching (FM) prior in generic
flow-based solvers. Each of their iterations combines a $k$-space gradient step, one for
PnP-Flow and three for FlowDPS, with FM-prior denoising. PnP-Flow averages five Monte-Carlo
samples per iteration, matching its published setting, whereas FlowDPS uses a single draw.
PnP-Flow uses a data-consistency step size of $10^{5}$ and FlowDPS $5{\times}10^{3}$, at both accelerations.
\end{enumerate}
ARNet, MRF-PnP, FlowDPS and PnP-Flow all recover the tissue maps by
post-hoc dictionary matching.

\parhead{Flow-matching prior.} 
The FM prior is a 3D U-Net from the guided-diffusion
toolbox~\cite{pmlr-v139-nichol21a,3540261.3540933}, with base width $64$, channel multipliers
$1{:}2{:}4{:}8{:}8$, two residual blocks per resolution, self-attention at the $4{\times}$ and
$8{\times}$ downsampled scales and at the bottleneck, and scale-shift normalisation. It operates on
$64^3$ TSMI patches with $10$ real channels, the real and imaginary parts of the $5$-coefficient
subspace. Training uses conditional optimal-transport flow matching~\cite{Lipman2022FlowMF}. We
draw $x_t$ along the straight-line interpolant between Gaussian noise at $t{=}0$ and a data patch at
$t{=}1$ for a uniform $t\in[0,1]$, and regress the network velocity onto the per-pair velocity under the
conditional flow-matching loss. We optimise with Adam at a constant learning rate $10^{-5}$ and no weight decay, with a
per-GPU batch of $8$ and an effective batch of $32$ in fp16 mixed precision, and draw $4096$ patches
per epoch for about $1600$ epochs. One prior is trained per fold on the other ten subjects.
The network has $277$M parameters, and training one fold takes about $22$ hours on four GPUs.

\parhead{Compute and reproducibility.} Priors are trained on four NVIDIA GH200 GPUs, and every reported runtime is measured on a single GH200. Each node provides four such GPUs, $288$
Arm Neoverse-V2 Grace CPU cores and $460$ GB of host memory, and runs SUSE Linux Enterprise Server
$15$ SP6. The environment is Python $3.13$, PyTorch
$2.11$ on CUDA $12.8$, MONAI $1.5$, the flow-matching library $1.0.10$, Accelerate $1.13$,
NumPy $2.3$, and NiBabel $5.4$. Every reconstruction fixes the PyTorch, CUDA, and NumPy seeds and runs
cuDNN in deterministic mode, so a run is reproducible given its checkpoint. We run each fold once in each study.
Every mean$\pm$SD in our tables measures variability across the
$11$ test subjects, not across repeats.

\section{Hyperparameter Study}
\label{sec:tuning}
\parhead{Hyperparameter tuning.} Every tuned setting of every method is chosen on subject s11 at each acceleration
and then fixed for all subjects. \methodname{} tunes only its prior weight $\lambda$. On s11 it gives the lowest
$\mathrm{MAPE}_{\mathrm{avg}}$ at $10^{-6}$ for $R{=}8$, as the $\lambda$ rows of Table~\ref{tab:param} show, and
at $4{\times}10^{-7}$ for $R{=}4$, from the grid $\{2,3,4,6\}{\times}10^{-7}$. Table~\ref{tab:baseline-tuning}
reports the step-size sweeps of the flow-based baselines.

\parhead{Hyperparameter sensitivity.} Table~\ref{tab:param} evaluates how the runtime and accuracy of
\methodname{} depend on its hyperparameters.
The study focuses on $R{=}8$ and on s11, the tuning subject. Specifically, we analyse $c$, $\lambda$,
$M_{\mathrm{MC}}$, $t_0$, $K$ and $K_{\mathrm{cg}}$, which are the Bloch-consistency weight, the prior weight,
the number of samples of the Monte-Carlo averaged denoising, the start of the flow-time schedule, the outer
iteration count, and the inner CG iteration count of the data-consistency step, respectively. When sweeping a
given parameter, all other values remain fixed at the default settings, which Table~\ref{tab:param} marks in bold. The Bloch-consistency weight $c$ affects the
TSMIs more than the tissue maps. Increasing it from $0.01$ to $0.3$ lowers the TSMI CD
while the mapping error remains almost unchanged, and increasing it further to
$1.0$ raises the mapping error above its initial value. 
Accuracy improves monotonically with the number of Monte-Carlo samples
$M_{\mathrm{MC}}$, with diminishing returns.
Accuracy is insensitive to the schedule start
$t_0$ over a broad range. 
It is nearly unchanged between $0.4$ and $0.85$, deteriorates gradually on either side of that
range, and degrades sharply at $0.95$, where the denoiser starts so close to the
clean end of the flow that it observes too little noise to correct the iterate. Increasing the
outer iteration budget beyond $K{=}10$ yields no benefit. Doubling and tripling it raises the
runtime by about the same factors while accuracy stays the same or deteriorates slightly. The inner CG iteration count
$K_{\mathrm{cg}}$ has almost no effect on accuracy over the range we evaluate.

Two sweeps at $R{=}8$ use all $11$ test subjects.
The first holds the runtime fixed and trades Monte-Carlo samples for outer iterations. With
$(M_{\mathrm{MC}},K){=}(5,14)$, $(2,18)$ and $(1,20)$, $\mathrm{MAPE}_{\mathrm{avg}}$ rises from
$5.96$ at the default $(10,10)$ to $6.08$, $6.32$ and $6.67$.
The second, in Table~\ref{tab:convergence}, sweeps $K$ for the three flow methods, whose means Figure~3 of
the main paper plots. \methodname{} reaches its plateau by $K{=}8$, and the main paper uses $K{=}10$.
FlowDPS and PnP-Flow approach their plateaus by $K{=}100$ but stay above \methodname{} at $K{=}5$,
PnP-Flow at more than five times its runtime. FlowDPS diverges on some subjects below $K{=}30$, so its rows
start there.

\parhead{Results without the tuning subject.} Since s11 is also one of the $11$ test subjects, Table~\ref{tab:no_s11} repeats the
main paper's results without it. The error of every method rises slightly and no ranking changes. Every
comparison that is significant over $11$ subjects remains significant over ten.

\section{Additional Quantitative Results}

\parhead{Per-tissue accuracy.} In Table~\ref{tab:pertissue}, \methodname{} attains the lowest MAPE and
RMSE in every entry at both accelerations, tied on three T2 RMSE entries. GM incurs
the larger error for \methodname{} in both maps and at both accelerations.

\parhead{Statistical significance.} In Table~\ref{tab:wilcoxon}, \methodname{} improves significantly on every
baseline in T1 MAPE, T2 MAPE and TSMI CD at both accelerations, with $p\leq0.005$, except
T2 MAPE against ARNet at $R{=}8$, where $p{=}0.014$.

\parhead{Proton density.} Table~\ref{tab:pd} reports the error on PD, which the main paper does not
score. PD has arbitrary units, so each map is scaled to the reference before scoring.
\methodname{} attains the lowest PD error at both accelerations, and a paired two-sided Wilcoxon
signed-rank test gives
$p<0.001$ against every baseline.

\parhead{Per-subject accuracy.} In Table~\ref{tab:persubject_r8}, \methodname{} attains the lowest error on all
$11$ subjects, so its lower mean is not carried by a few subjects.

\begin{figure*}[t]
\centering
\includegraphics[width=\textwidth]{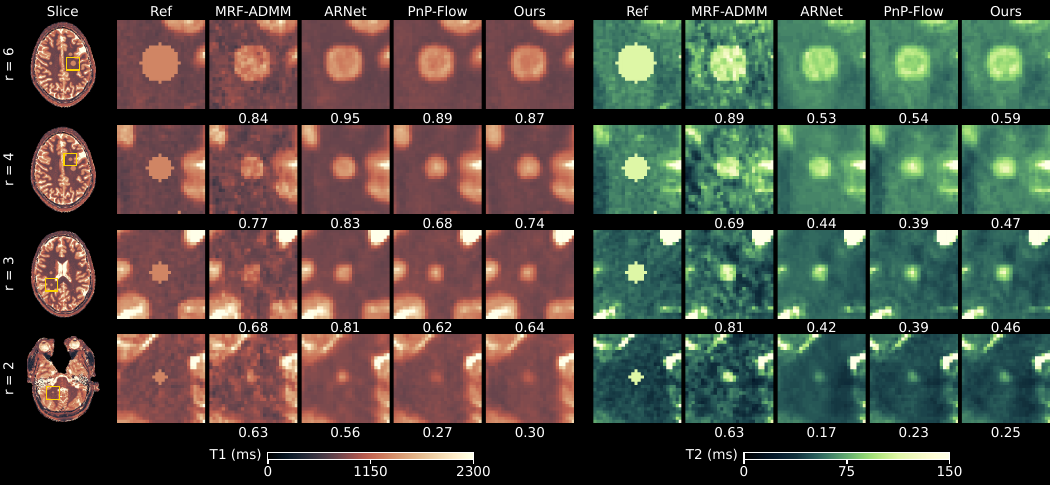}
\caption{Simulated white-matter lesions in s11 at $R{=}8$, T1 on the left and T2 on the right. Each row shows one
lesion of radius $r$ voxels in a $28{\times}28$-voxel axial crop through its centre, marked on the reference T1 in
the Slice column. The number under each reconstruction is the contrast ratio of the lesion shown, as defined in
Table~\ref{tab:lesions}.}
\label{fig:appendix_lesions}
\end{figure*}

\section{Additional Ablation Studies}

\begin{table*}[t]
\centering
\small
\setlength{\tabcolsep}{3.5pt}
\begin{tabular}{l cccc cccc}
\toprule
 & \multicolumn{4}{c}{$R{=}8$} & \multicolumn{4}{c}{$R{=}4$} \\
\cmidrule(lr){2-5}\cmidrule(lr){6-9}
Variant
  & T1 MAPE\,$\downarrow$ & T2 MAPE\,$\downarrow$ & TSMI CD\,$\downarrow$ & $\mathrm{MAPE}_{\mathrm{avg}}$\,$\downarrow$
  & T1 MAPE\,$\downarrow$ & T2 MAPE\,$\downarrow$ & TSMI CD\,$\downarrow$ & $\mathrm{MAPE}_{\mathrm{avg}}$\,$\downarrow$ \\
 & (\%) & (\%) & ($\times10^{-3}$) & (\%) & (\%) & (\%) & ($\times10^{-3}$) & (\%) \\
\midrule
\rowcolor{gray!15}
\methodname{}
  & $5.02\phantom{_{(+0.00)}}$
  & $6.91\phantom{_{(+0.00)}}$
  & $0.85\phantom{_{(+00\%)}}$
  & $5.96\phantom{_{(+0.00)}}$
  & $4.02\phantom{_{(+0.00)}}$
  & $5.64\phantom{_{(+0.00)}}$
  & $0.57\phantom{_{(+00\%)}}$
  & $4.83\phantom{_{(+0.00)}}$ \\
$-$\,Monte-Carlo averaging
  & $5.52_{\textcolor{deltaup}{(+0.51)}}$
  & $7.51_{\textcolor{deltaup}{(+0.60)}}$
  & $1.01_{\textcolor{deltaup}{(+20\%)}}$
  & $6.52_{\textcolor{deltaup}{(+0.55)}}$
  & $4.45_{\textcolor{deltaup}{(+0.44)}}$
  & $6.19_{\textcolor{deltaup}{(+0.55)}}$
  & $0.69_{\textcolor{deltaup}{(+21\%)}}$
  & $5.32_{\textcolor{deltaup}{(+0.50)}}$ \\
$-$\,in-loop DM
  & $5.21_{\textcolor{deltaup}{(+0.19)}}$
  & $6.97_{\textcolor{deltaup}{(+0.06)}}$
  & $0.93_{\textcolor{deltaup}{(+10\%)}}$
  & $6.09_{\textcolor{deltaup}{(+0.13)}}$
  & $4.19_{\textcolor{deltaup}{(+0.18)}}$
  & $5.76_{\textcolor{deltaup}{(+0.12)}}$
  & $0.69_{\textcolor{deltaup}{(+21\%)}}$
  & $4.98_{\textcolor{deltaup}{(+0.15)}}$ \\
$-$\,both
  & $5.93_{\textcolor{deltaup}{(+0.91)}}$
  & $7.87_{\textcolor{deltaup}{(+0.96)}}$
  & $1.19_{\textcolor{deltaup}{(+40\%)}}$
  & $6.90_{\textcolor{deltaup}{(+0.94)}}$
  & $4.84_{\textcolor{deltaup}{(+0.82)}}$
  & $6.60_{\textcolor{deltaup}{(+0.96)}}$
  & $0.88_{\textcolor{deltaup}{(+54\%)}}$
  & $5.72_{\textcolor{deltaup}{(+0.89)}}$ \\
\bottomrule
\end{tabular}
\caption{Removing Monte-Carlo averaging and in-loop dictionary matching, singly and together ($-$\,both), as means
over the $11$ test subjects. Subscripts: increase over \methodname{}.}
\label{tab:joint_removal}

\bigskip
\centering
\small
\setlength{\tabcolsep}{3.5pt}
\begin{tabular}{l cccc cccc}
\toprule
 & \multicolumn{4}{c}{$R{=}8$} & \multicolumn{4}{c}{$R{=}4$} \\
\cmidrule(lr){2-5}\cmidrule(lr){6-9}
Prior
  & T1 MAPE\,$\downarrow$ & T2 MAPE\,$\downarrow$ & TSMI CD\,$\downarrow$ & $\mathrm{MAPE}_{\mathrm{avg}}$\,$\downarrow$
  & T1 MAPE\,$\downarrow$ & T2 MAPE\,$\downarrow$ & TSMI CD\,$\downarrow$ & $\mathrm{MAPE}_{\mathrm{avg}}$\,$\downarrow$ \\
 & (\%) & (\%) & ($\times10^{-3}$) & (\%) & (\%) & (\%) & ($\times10^{-3}$) & (\%) \\
\midrule
\rowcolor{gray!15}
\methodname{}
  & $5.02\phantom{_{(+0.00)}}$
  & $6.91\phantom{_{(+0.00)}}$
  & $0.85\phantom{_{(+00\%)}}$
  & $5.96\phantom{_{(+0.00)}}$
  & $4.02\phantom{_{(+0.00)}}$
  & $5.64\phantom{_{(+0.00)}}$
  & $0.57\phantom{_{(+00\%)}}$
  & $4.83\phantom{_{(+0.00)}}$ \\
Gaussian denoiser
  & $5.60_{\textcolor{deltaup}{(+0.58)}}$
  & $7.12_{\textcolor{deltaup}{(+0.21)}}$
  & $0.99_{\textcolor{deltaup}{(+16\%)}}$
  & $6.36_{\textcolor{deltaup}{(+0.39)}}$
  & $4.32_{\textcolor{deltaup}{(+0.31)}}$
  & $5.75_{\textcolor{deltaup}{(+0.11)}}$
  & $0.65_{\textcolor{deltaup}{(+13\%)}}$
  & $5.04_{\textcolor{deltaup}{(+0.21)}}$ \\
\bottomrule
\end{tabular}
\caption{Our U-Net retrained as a Gaussian denoiser in place of the FM prior, in the same solver, as means over the
$11$ test subjects. $\lambda$ is chosen on s11 for each prior. Subscripts: increase over \methodname{}.}
\label{tab:gaussian_control}
\end{table*}

\parhead{Effectiveness of Monte-Carlo averaging and dictionary matching.} The main paper removes these two
components one at a time, and Table~\ref{tab:joint_removal} also removes them together.
Removing both raises $\mathrm{MAPE}_{\mathrm{avg}}$ by $0.94$ at $R{=}8$ and $0.89$ at $R{=}4$, more than the two
single removals add up to, and the same holds for every other error. Each component thus makes up for part of
the other when it is removed alone, so the single removals understate how much the two contribute together.

\parhead{Effectiveness of the FM prior.} Table~\ref{tab:gaussian_control} replaces the FM prior by
our U-Net retrained in each fold as a Gaussian denoiser, with an unweighted mean-squared-error loss over
log-uniform noise levels, and run at $1.5$ times each iteration's noise level, the factor best on s11. It is worse
on every metric at both
accelerations ($p\leq0.010$), by
$0.39$ points of $\mathrm{MAPE}_{\mathrm{avg}}$ at $R{=}8$ and $0.21$ at $R{=}4$. A likely reason is the weighting
of the two losses. Written as a denoising error at noise level $\sigma=(1-t)/t$, the flow-matching loss with $t$
drawn uniformly weights each $\log\sigma$ by $1/\sigma$ relative to the Gaussian denoiser's loss, so it trains the
prior hardest at the low noise levels of the last iterations.

\section{Robustness}

\begin{table*}[t]
\begin{minipage}[t]{0.48\textwidth}
\centering
\small
\setlength{\tabcolsep}{4pt}
\begin{tabular}{l rrr rrr}
\toprule
 & \multicolumn{3}{c}{Interleaved} & \multicolumn{3}{c}{Non-interleaved} \\
\cmidrule(lr){2-4}\cmidrule(lr){5-7}
Method & T1 & T2 & avg & T1 & T2 & avg \\
\midrule
\multicolumn{7}{l}{\textit{$R{=}8$}} \\
ARNet & $5.39$ & $6.88$ & $6.13$ & $8.27$ & $10.16$ & $9.21$ \\
\rowcolor{gray!15}\textbf{\methodname{}} & $5.02$ & $6.91$ & $5.96$ & $6.88$ & $9.18$ & $8.03$ \\
\midrule
\multicolumn{7}{l}{\textit{$R{=}4$}} \\
ARNet & $4.36$ & $5.81$ & $5.09$ & $6.12$ & $8.48$ & $7.30$ \\
\rowcolor{gray!15}\textbf{\methodname{}} & $4.02$ & $5.64$ & $4.83$ & $5.33$ & $7.79$ & $6.56$ \\
\bottomrule
\end{tabular}
\caption{T1, T2 and average MAPE (\%) with interleaved and non-interleaved subsampling, with no model retrained
and no hyperparameter changed. Means over the $11$ test subjects. ARNet at $R{=}8$ is the model trained for
$10^{4}$ epochs.}
\label{tab:regular}
\end{minipage}\hfill
\begin{minipage}[t]{0.48\textwidth}
\centering
\small
\setlength{\tabcolsep}{3pt}
\begin{tabular}{l rrrrrr}
\toprule
 & \multicolumn{2}{c}{T1 CR\,$\uparrow$} & \multicolumn{2}{c}{T2 CR\,$\uparrow$}
 & \multicolumn{2}{c}{$\mathrm{MAPE}_{\mathrm{avg}}$ (\%)\,$\downarrow$} \\
\cmidrule(lr){2-3}\cmidrule(lr){4-5}\cmidrule(lr){6-7}
Method & $r{=}2$ & $r{\geq}3$ & $r{=}2$ & $r{\geq}3$ & lesion & non-lesion \\
\midrule
MRF-ADMM
  & $0.62$
  & $0.78$
  & $0.70$
  & $0.76$
  & $14.96$
  & $8.37$ \\
ARNet
  & $0.58$
  & $0.83$
  & $0.27$
  & $0.45$
  & $19.64$
  & $5.42$ \\
PnP-Flow
  & $0.25$
  & $0.74$
  & $0.23$
  & $0.44$
  & $23.14$
  & $5.63$ \\
\rowcolor{gray!15}
\methodname{}
  & $0.31$
  & $0.76$
  & $0.29$
  & $0.50$
  & $21.25$
  & $5.32$ \\
\bottomrule
\end{tabular}
\caption{Simulated white-matter lesions in s11 at $R{=}8$. The eight lesions are spheres of radius $r{=}2$, $3$, $4$
and $6$ voxels, two of each, whose T1 and T2 are $1.6$ and $1.8$ times those of normal white matter. A contrast ratio
(CR) of $1$ means the reconstruction keeps all of a lesion's contrast, and $0$ means the lesion is erased.
$\mathrm{MAPE}_{\mathrm{avg}}$ is measured in the lesions and in the non-lesion white and grey matter.}
\label{tab:lesions}
\end{minipage}
\end{table*}

\parhead{Different subsampled trajectories.} All other experiments subsample the $48$ spiral readout groups in a
time-interleaved way~\cite{Cao2021OptimizedMS}: frame $l$ keeps group $g$ when $\mathrm{mod}(l-g,R)=0$, so the
kept groups shift by one from frame to frame and every $R$ consecutive frames together cover all $48$ groups. To
test robustness to a change of the subsampled trajectory, Table~\ref{tab:regular} uses non-interleaved groups
instead, keeping the same groups, those with $\mathrm{mod}(g,R)=0$, in every frame.
With no model retrained and no hyperparameter changed, \methodname{} keeps a lower $\mathrm{MAPE}_{\mathrm{avg}}$ than
ARNet, and its $\mathrm{MAPE}_{\mathrm{avg}}$ rises less, on all $11$ subjects at both accelerations.

\parhead{Simulated lesions.} Table~\ref{tab:lesions} adds eight white-matter lesions to s11,
simulated in the measurements at $R{=}8$. \methodname{}, whose prior is learned on healthy subjects, partly erases
the lesions, yet keeps the most T2 contrast of the learned methods and has the lowest non-lesion error of all
methods.
Figure~\ref{fig:appendix_lesions} shows one lesion of each radius.

\begin{table*}[t]
\centering
\small
\setlength{\tabcolsep}{5pt}
\begin{tabular}{l ccc c ccc}
\toprule
 & \multicolumn{3}{c}{$R{=}8$} & & \multicolumn{3}{c}{$R{=}4$} \\
\cmidrule(lr){2-4}\cmidrule(lr){6-8}
Method & T1 MAPE\,$\downarrow$ & T2 MAPE\,$\downarrow$ & TSMI CD\,$\downarrow$ & & T1 MAPE\,$\downarrow$ & T2 MAPE\,$\downarrow$ & TSMI CD\,$\downarrow$ \\
 & (\%) & (\%) & ($\times10^{-3}$) & & (\%) & (\%) & ($\times10^{-3}$) \\
\midrule
\multicolumn{8}{l}{\textit{Comparison, mean$\pm$SD}} \\
SVD-MRF & $15.14_{\pm0.79}$ & $29.78_{\pm2.04}$ & $39.23_{\pm3.49}$ &  & $9.72_{\pm0.51}$ & $15.97_{\pm0.99}$ & $15.93_{\pm1.49}$ \\
MRF-ADMM & $7.82_{\pm0.51}$ & $11.59_{\pm0.90}$ & $2.05_{\pm0.29}$ &  & $5.57_{\pm0.37}$ & $7.87_{\pm0.61}$ & $1.03_{\pm0.15}$ \\
LLR & $8.46_{\pm0.57}$ & $7.87_{\pm0.64}$ & $3.29_{\pm0.40}$ &  & $6.08_{\pm0.39}$ & $6.13_{\pm0.40}$ & $2.59_{\pm0.28}$ \\
LRTV & $6.59_{\pm0.41}$ & $7.72_{\pm0.56}$ & $2.74_{\pm0.38}$ &  & $4.93_{\pm0.33}$ & $6.20_{\pm0.43}$ & $1.97_{\pm0.23}$ \\
ARNet & $5.67_{\pm0.43}$ & $\underline{7.31}_{\pm0.57}$ & $1.17_{\pm0.19}$ &  & $4.41_{\pm0.28}$ & $\underline{5.90}_{\pm0.43}$ & $\underline{0.72}_{\pm0.10}$ \\
MRF-PnP & $\underline{5.57}_{\pm0.37}$ & $7.95_{\pm0.63}$ & $1.38_{\pm0.20}$ &  & $\underline{4.31}_{\pm0.29}$ & $6.00_{\pm0.42}$ & $1.09_{\pm0.14}$ \\
FlowDPS & $9.26_{\pm1.49}$ & $10.42_{\pm1.20}$ & $2.54_{\pm0.78}$ &  & $8.94_{\pm1.46}$ & $10.11_{\pm1.16}$ & $2.37_{\pm0.75}$ \\
PnP-Flow & $5.64_{\pm0.67}$ & $7.44_{\pm0.51}$ & $\underline{1.07}_{\pm0.21}$ &  & $5.14_{\pm0.77}$ & $6.59_{\pm0.59}$ & $0.87_{\pm0.23}$ \\
\rowcolor{gray!15}\textbf{\methodname} & $\mathbf{5.08}_{\pm0.44}$ & $\mathbf{6.98}_{\pm0.45}$ & $\mathbf{0.86}_{\pm0.13}$ &  & $\mathbf{4.07}_{\pm0.33}$ & $\mathbf{5.72}_{\pm0.37}$ & $\mathbf{0.59}_{\pm0.08}$ \\
\midrule
\multicolumn{8}{l}{\textit{Component ablation, change from \methodname{}}} \\
$-$\,Monte-Carlo averaging & $5.59_{\textcolor{deltaup}{(+0.51)}}$ & $7.59_{\textcolor{deltaup}{(+0.61)}}$ & $1.03_{\textcolor{deltaup}{(+19\%)}}$ &  & $4.51_{\textcolor{deltaup}{(+0.44)}}$ & $6.27_{\textcolor{deltaup}{(+0.55)}}$ & $0.71_{\textcolor{deltaup}{(+21\%)}}$ \\
$+$\,Fixed $t{=}0.8$ & $5.48_{\textcolor{deltaup}{(+0.40)}}$ & $8.41_{\textcolor{deltaup}{(+1.43)}}$ & $1.13_{\textcolor{deltaup}{(+30\%)}}$ &  & $5.09_{\textcolor{deltaup}{(+1.02)}}$ & $10.47_{\textcolor{deltaup}{(+4.75)}}$ & $1.17_{\textcolor{deltaup}{(+99\%)}}$ \\
$-$\,in-loop DM & $5.28_{\textcolor{deltaup}{(+0.20)}}$ & $7.05_{\textcolor{deltaup}{(+0.07)}}$ & $0.95_{\textcolor{deltaup}{(+11\%)}}$ &  & $4.25_{\textcolor{deltaup}{(+0.18)}}$ & $5.85_{\textcolor{deltaup}{(+0.13)}}$ & $0.71_{\textcolor{deltaup}{(+21\%)}}$ \\
$-$\,random spatial shift & $5.26_{\textcolor{deltaup}{(+0.18)}}$ & $7.11_{\textcolor{deltaup}{(+0.12)}}$ & $0.91_{\textcolor{deltaup}{(+5\%)}}$ &  & $4.16_{\textcolor{deltaup}{(+0.09)}}$ & $5.78_{\textcolor{deltaup}{(+0.06)}}$ & $0.61_{\textcolor{deltaup}{(+4\%)}}$ \\
$+$\,patch overlap & $5.00_{\textcolor{deltadown}{(-0.08)}}$ & $6.91_{\textcolor{deltadown}{(-0.08)}}$ & $0.84_{\textcolor{deltadown}{(-3\%)}}$ &  & $4.00_{\textcolor{deltadown}{(-0.07)}}$ & $5.65_{\textcolor{deltadown}{(-0.07)}}$ & $0.57_{\textcolor{deltadown}{(-3\%)}}$ \\
\bottomrule
\end{tabular}

\vspace{0.6em}
\setlength{\tabcolsep}{4.5pt}
\begin{tabular}{l cccccccccc}
\toprule
 & \multicolumn{10}{c}{$\mathrm{MAPE}_{\mathrm{avg}}$ (\%)\,$\downarrow$ at $R{=}8$, iteration budget $K$} \\
\cmidrule(lr){2-11}
Method & $2$ & $3$ & $5$ & $8$ & $10$ & $30$ & $40$ & $50$ & $70$ & $100$ \\
\midrule
PnP-Flow & $9.15$ & $8.00$ & $7.30$ & -- & $6.89$ & $6.63$ & -- & -- & -- & $6.54$ \\
FlowDPS & -- & -- & -- & -- & -- & $10.13$ & $10.04$ & $9.97$ & $9.87$ & $9.84$ \\
\rowcolor{gray!15}\textbf{\methodname} & $8.46$ & $7.28$ & $6.29$ & $6.04$ & $6.03$ & -- & -- & -- & -- & -- \\
\bottomrule
\end{tabular}
\caption{The main paper's comparison, ablation and convergence results without s11, over the other
ten test subjects. Ablation subscripts: change from \methodname{},
in points for MAPE and relative for TSMI CD. Comparison block: best in bold, second best underlined.}
\label{tab:no_s11}
\end{table*}

\section{Additional Qualitative Results}

\begin{figure*}[p]
\centering
\includegraphics[width=0.485\textwidth]{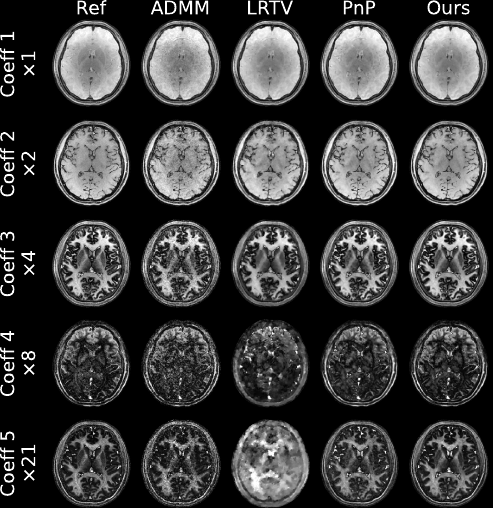}\hfill
\includegraphics[width=0.485\textwidth]{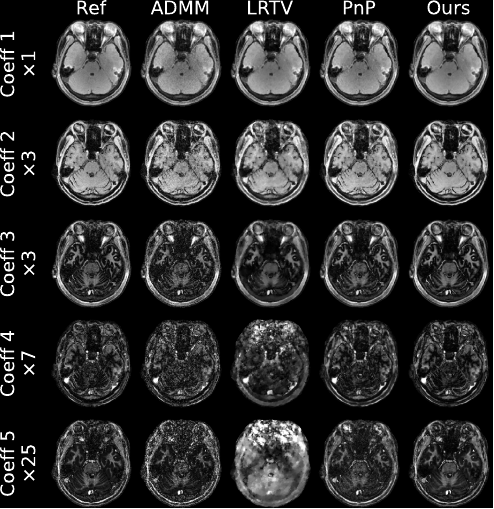}\\[4pt]
\includegraphics[width=0.485\textwidth]{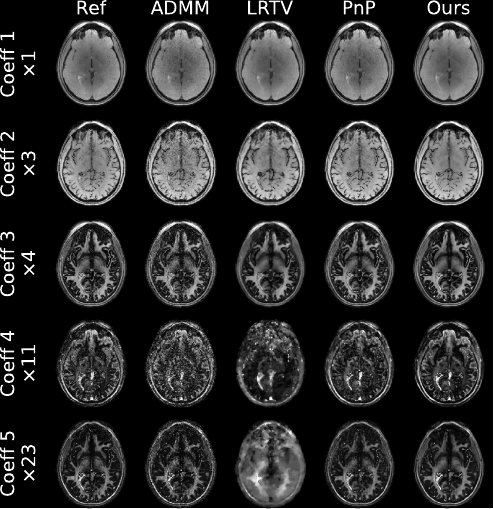}\hfill
\includegraphics[width=0.485\textwidth]{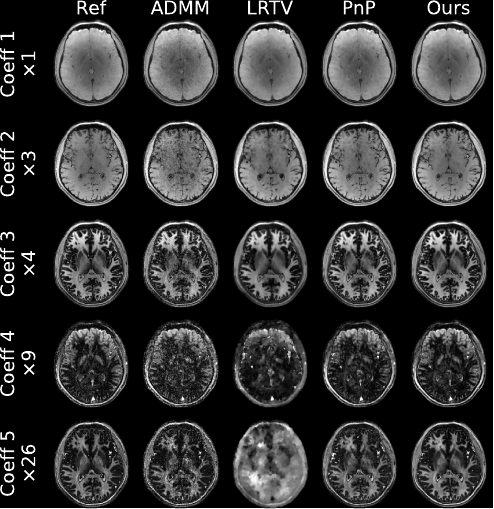}
\caption{
Reconstructed TSMIs at $R{=}8$ for test subjects s4 (two slices, top), s6 (bottom, left) and s9
(bottom, right). Rows are the five SVD coefficient images in magnitude, scaled by the printed gain. ADMM and PnP
are MRF-ADMM and MRF-PnP.}
\label{fig:appendix_tsmi}
\end{figure*}

\parhead{Compressed TSMI subspace.}
In Figure~\ref{fig:appendix_tsmi}, the first two coefficient images carry nearly all the signal energy, and all
methods reconstruct them well.
However, noticeable differences emerge starting at the third channel and compound with higher channel indices.
MRF-ADMM, without a spatial prior, retains the overall anatomy but leaves strong aliasing artefacts. LRTV severely degrades anatomical details on coefficient channels four and five. On these same channels, MRF-PnP preserves structural outlines but over-smooths internal textures while leaving residual aliasing.
\methodname{} resolves fine grey- and white-matter structures even on the fifth channel.

\begin{figure*}[p]
\centering
\includegraphics[width=0.485\textwidth]{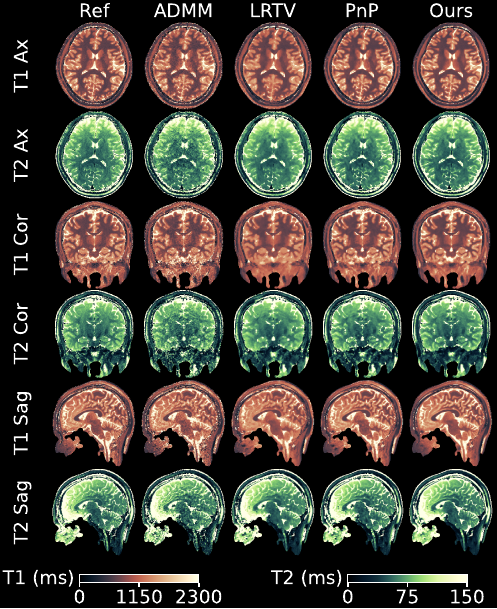}\hfill
\includegraphics[width=0.485\textwidth]{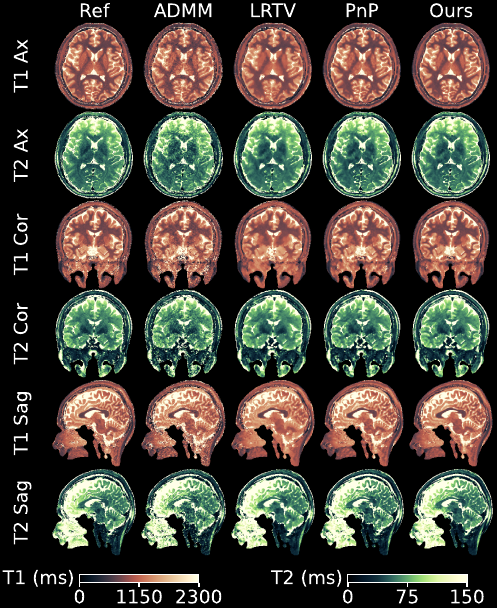}\\[4pt]
\includegraphics[width=0.485\textwidth]{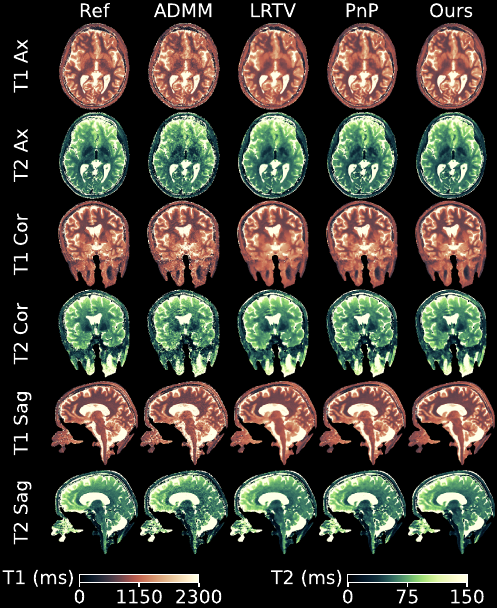}\hfill
\includegraphics[width=0.485\textwidth]{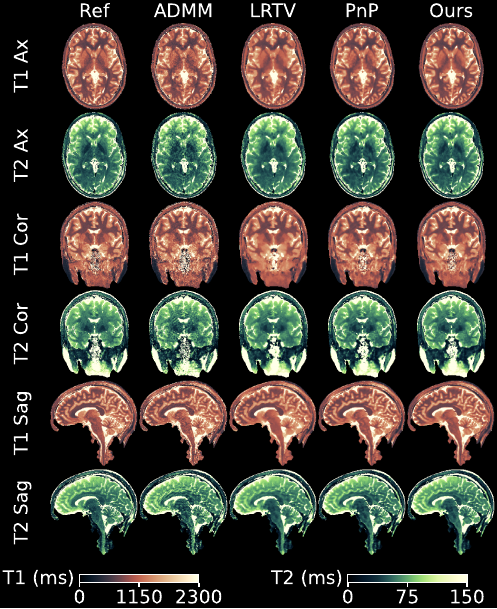}
\caption{Reconstructed T1 and T2 maps at $R{=}8$ for the test subjects s2 and s4 (top), s5 and s11 (bottom),
in axial, coronal and sagittal views (Ax, Cor, Sag), T1 above T2. ADMM and PnP are MRF-ADMM and MRF-PnP.}
\label{fig:appendix_maps}
\end{figure*}

\parhead{Volumetric T1 and T2 maps.}
In Figure~\ref{fig:appendix_maps}, the MRF-ADMM maps are granular, most visibly in T2. LRTV
over-smooths and blunts the boundary between cortex and white matter and overestimates T2. 
MRF-PnP is smoother than the reference but preserves that boundary.
\methodname{} follows the reference in every plane, and the same pattern holds across all four
subjects.

\raggedbottom
\bibliography{flowqmap}